\documentclass{article} 
\usepackage{iclr2027_conference,times}

\usepackage{amsmath,amsfonts,bm}

\def\eqref#1{equation~\ref{#1}}

\def\1{\bm{1}}

\DeclareMathAlphabet{\mathsfit}{\encodingdefault}{\sfdefault}{m}{sl}
\SetMathAlphabet{\mathsfit}{bold}{\encodingdefault}{\sfdefault}{bx}{n}

\usepackage{hyperref}
\usepackage{url}
\usepackage{graphicx}
\usepackage{placeins}
\usepackage{subcaption}
\usepackage{float}
\usepackage{booktabs}
\usepackage{algorithm}
\usepackage{wrapfig}
\usepackage[noend]{algpseudocode}
\title{Spatially Adaptive Convolutions via \\ Attention-Routed Expert Mixtures }

\author{Saeshwaran Arul Murugan \\
Department of Computer Science and Engineering\\
Shiv Nadar University Chennai\\
Chennai, India \\
\texttt{saeshwaran22110129@snuchennai.edu.in} \\
\And
Amsaprabhaa Mathivaanan \\
Department of Computer Science and Engineering \\
Shiv Nadar University Chennai \\
Chennai, India\\
\texttt{amsaprabhaam@snuchennai.edu.in} \\
}

\iclrfinalcopy 
\begin{document}

\maketitle 

\begin{abstract}
Convolutional autoencoders have been widely used for image reconstruction
due to the local receptive fields and inductive biases of convolutional
operators. However, conventional convolution applies the same learned
transformation across spatial locations, limiting the ability of a single
operator to adapt to heterogeneous local structures. We investigate
whether this limitation can be addressed by learning a spatially varying
composition of distinct convolutional transformations. We propose a
mixture-of-experts (MoE) based adaptive convolutional autoencoder in which
a fixed bank of structurally heterogeneous three-dimensional convolutional
experts provides distinct transformations, while a spatial routing
mechanism determines their contributions at different locations. In the
encoder, localized window representations are processed by an attention
module to produce spatially varying expert weights, which are interpolated
to form a dense routing field. The resulting formulation retains the
parameters of the individual experts while allowing their effective
composition to vary spatially. We evaluate the framework on three-dimensional magnetic resonance imaging
(MRI) reconstruction using the IXI-T1 dataset, focusing on the behavior of
the learned experts and their spatial routing. The individual experts
exhibit systematically different responses to image structure and spatial
frequency, while routing redistributes their contributions across the
feature map and retains a soft, non-uniform mixture rather than hard expert
assignment. These observations are
consistent with functional specialization emerging among heterogeneous
convolutional operators through spatial routing.
\end{abstract}

\section{Introduction}

Convolutional neural networks (CNNs) have been a foundational architecture
for visual representation learning, owing to the ability of convolutional
operators to efficiently aggregate local spatial information
\citep{he_deep_2015, singh_context_2022}. A conventional convolution applies
shared learned kernels across the spatial extent of a feature map, providing
an effective and parameter-efficient inductive bias that includes
translation equivariance. However, this spatial weight sharing does not
explicitly account for variations in local structure across different
spatial regions \citep{cohen_group_2016, dai_deformable_2017,
su_pixel-adaptive_2019}.

This limitation has motivated extensive work on adaptive feature and
convolutional operators, in which the effective transformation is
conditioned on the input or its features
\citep{hu_squeeze-and-excitation_2019, brabandere_dynamic_2016,
yang_condconv_2020}, as well as spatially adaptive operators that allow
the transformation to vary across spatial locations
\citep{su_pixel-adaptive_2019, li_involution_2021,
chandran_adaptive_2021, chen_tvconv_2022}. Dynamic and conditional
convolution methods learn combinations of multiple kernels conditioned on
the input, while other approaches adapt convolutional parameters,
receptive fields, or sampling locations
\citep{yang_condconv_2020, chen_dynamic_2020, li_omni-dimensional_2022}.
These approaches demonstrate ways of relaxing the fixed nature of
convolution, but primarily do so by modifying or modulating the
convolutional operator itself.

A complementary way to address this limitation is provided by
Mixture-of-Experts (MoE), which combines a collection of learned expert
transformations with a learned routing mechanism that determines their
contributions \citep{jacobs_adaptive_1991, shazeer_outrageously_2017}.
This allows different regions of a representation to use different
combinations of learned transformations rather than being constrained to a
single shared transformation \citep{dryden_spatial_2022}. From this
perspective, MoE offers a complementary form of adaptation: instead of
modifying a single convolutional operator, multiple transformations can be
made available while their relative contributions vary according to the
input and spatial context.

We explore this idea using a fixed bank of structurally heterogeneous
three-dimensional convolutional operators, each defined by a distinct
local transformation. An attention-based spatial router determines the
contribution of each expert across the feature map, allowing different
combinations of transformations to be applied at different locations.
This formulation provides a controlled setting for investigating whether
spatial routing is associated with differentiated behavior among
heterogeneous convolutional experts, and how their responses and routed
contributions relate to image structure and frequency characteristics. We
evaluate this framework on three-dimensional MRI reconstruction using the
IXI-T1 dataset, focusing our
analysis on the behavior of the learned experts and their spatial routing
patterns.

Our contributions are summarized as follows:
\begin{itemize}
    \item We introduce a spatially adaptive convolutional formulation
    consisting of structurally heterogeneous 3D convolutional experts
    with fixed parameters and spatially varying attention-based routing.

    \item We characterize the responses of the heterogeneous experts and
    their routed contributions with respect to image structure and
    frequency characteristics, providing evidence of differentiated expert
    behavior consistent with functional specialization.

    \item We analyze the resulting spatial routing behavior and expert
    composition, showing how the router forms a soft, non-uniform mixture
    of transformations across the feature map, and evaluate the formulation
    on 3D MRI reconstruction against uniform expert aggregation and
    alternative autoencoder architectures.
\end{itemize}

\section{Related Work}
\label{gen_inst}

\paragraph{Adaptive Convolution.}
Conventional convolution applies the same learned kernel across all
spatial locations. This fixed transformation has motivated approaches that
make the effective transformation adaptive to the input, with different
methods introducing adaptation at different levels of the representation or
convolutional operator. One early form of feature-level adaptation is
Squeeze-and-Excitation Networks~\citep{hu_squeeze-and-excitation_2019},
which recalibrate feature channels according to the input. Dynamic
Convolution~\citep{chen_dynamic_2020} instead learns a bank of convolutional
kernels and uses attention to compute input-dependent weights for combining
them. KAConv~\citep{shan_kaconv_2022} extends this idea by introducing
spatially varying attention over kernel components. ODConv~\citep{li_omni-dimensional_2022}
further generalizes dynamic convolution by introducing attention along
multiple dimensions of the convolutional kernel, including the number of
kernels, input channels, output channels, and spatial kernel dimensions.
GLAU~\citep{zheng_dynamic_2024} combines global channel attention with local
spatial attention to generate convolutional kernels that adapt to both
channel and spatial context. Other approaches have considered adaptation
through the effective receptive field~\citep{lee_learning_2019} or through
learned sampling geometry~\citep{dages_metric_2025}. Together, these
methods demonstrate that the fixed convolutional operator can be made more
flexible by adapting its parameters, receptive field, or sampling structure
according to the input.

\paragraph{Mixture-of-Experts and Spatial Routing.}
Mixture-of-Experts (MoE) provides a complementary approach to adaptive
computation by representing a transformation using multiple expert
functions and a learned routing mechanism. In vision, MoE methods have
explored different routing granularities, including token-level and
spatially varying routing, allowing expert contributions to differ across
regions of an input~\citep{riquelme_scaling_2021,dryden_spatial_2022}.
This spatial perspective is particularly relevant for visual data
containing heterogeneous structures, where different regions may benefit
from different combinations of transformations rather than sharing a
single expert assignment~\citep{han_vimoe_2025}. MoE has also been
incorporated directly into convolutional architectures, where convolutional
transformations serve as the expert functions within CNNs. For example,
ConvMoE~\citep{zhang_robust_2023} uses convolutional layers as experts,
establishing a direct connection between expert-based adaptive computation
and convolutional representations.

These two directions provide complementary forms of adaptation. Adaptive
convolution methods modify or modulate the convolutional operator itself,
whereas MoE methods retain multiple transformations as distinct experts
and learn how their contributions are combined. We investigate the latter
form of adaptation using a fixed bank of structurally heterogeneous
three-dimensional convolutional operators and spatially varying
attention-based routing, with particular emphasis on the resulting expert
responses and their functional differentiation.

\begin{figure}[H]
\begin{center}
\includegraphics[width=0.7\columnwidth]{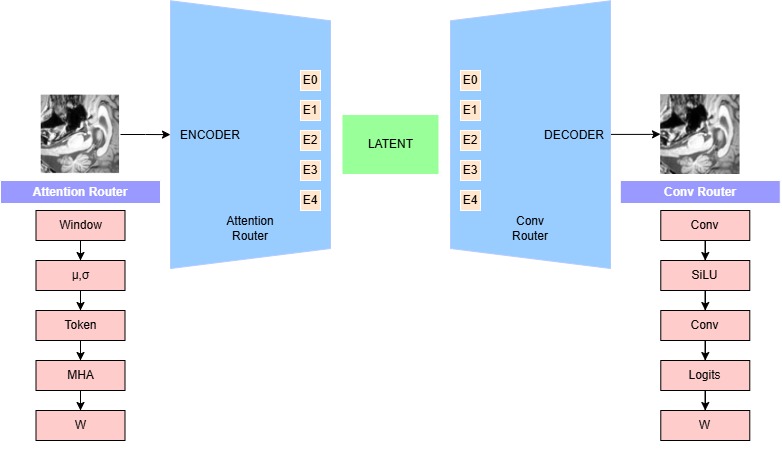}
\end{center}
\caption{Architectural Overview of the Proposed Spatially Adaptive Convolution Architecture}
\label{architecture}
\end{figure}

\section{Methods}
\label{headings}
We formulate spatially adaptive convolution using a fixed bank of structurally heterogeneous 3D convolutional operators and a learned router that determines their contribution at different spatial locations. 

Adaptive convolutions serve two complementary roles in our autoencoder. In the encoder, spatially adaptive mixtures of convolutional experts transform the image into a latent representation. While the decoder adapts the transformations to reconstruct the image from the latent.  The encoder and decoder contain four and three convolutional blocks respectively. To limit computational overhead from adaptive routing, we apply routing in the deeper encoder blocks and the first decoder block. A formal derivation of the proposed spatially adaptive convolution formulation is provided in
Appendix~\ref{app:mathematical_formulation}.

\begin{table}[H]
\centering
\caption{Structural characteristics of the encoder and decoder experts.}
\label{tab:expert-tab}
\begin{tabular}{c p{0.25\columnwidth} p{0.25\columnwidth} p{0.19\columnwidth}}
\toprule
\textbf{Expert} &
\textbf{Encoder} &
\textbf{Decoder} &
\textbf{Characteristics} \\
\midrule

$E_0$ &
Low-pass $1\times3\times3 \rightarrow 1\times1\times1$ &
$1\times1\times1$ on low-pass component &
Low-frequency / smoothing \\

$E_1$ &
$1\times1\times1$ &
$1\times1\times1$ on high-pass residual &
High-frequency-conditioned \\

$E_2$ &
$1\times3\times3$ &
$1\times3\times3$ &
In-plane spatial mixing \\

$E_3$ &
$3\times1\times1$ &
$3\times1\times1$ &
Through-plane \\

$E_4$ &
$1\times1\times1$ &
$1\times1\times1$ &
Pointwise \\

\bottomrule
\end{tabular}
\end{table}

\subsection{Encoder}

We divide our encoder into two parts, early encoder and deep encoder each using two encoder encoder blocks, with spatial downsampling between consecutive blocks. Each downsampling block reduces the in-plane spatial dimensions according to \begin{math} D, H, W \rightarrow D, H/2, W/2 \end{math}. while preserving the through-plane dimension. Each encoder block
contains five heterogeneous convolutional experts \begin{math} E0, \ldots E4 \end{math}. Table \ref{tab:expert-tab} shows the convolutions used in each expert and its characteristics. The early encoders use the experts, but do not perform routing. 

We introduce spatial routing in the deep encoder. Where the expert contributions are weighted according to the learned spatially varying coefficients.

\subsubsection{Routing Processing}
To construct the input to the routing network, we first normalize the feature representation spatially on a per-channel basis. We additionally extract a high-frequency component using a local average filter, \begin{math} x_{\mathrm{HF}} = x-\operatorname{AvgPool}_{3\times3\times3}(x),
\end{math} and add a scaled version of this component to the normalized representation. This provides the routing network with information about local feature variation in addition to the underlying feature representation.

The resulting representation is downsampled in the in-plane dimensions by a factor of two and projected to a reduced number of channels. A second high-frequency component is then computed from this reduced
representation and combined with its low-frequency component. Specifically,
we use \begin{math} x_{\mathrm{HF}} = x_{\mathrm{low}} -\operatorname{AvgPool}_{3\times3\times3} (x_{\mathrm{low}}) \end{math} and construct the routing representation as \begin{math} x_{\mathrm{route}} = x_{\mathrm{low}}+0.5x_{\mathrm{HF}}. \end{math}
The coefficient $0.5$ is used as a heuristic scaling factor. This preprocessed representation is subsequently partitioned into spatial windows for token construction and attention-based routing.

\subsubsection{Window Tokenization and Attention}

We partition the feature representation into non-overlapping three-dimensional spatial windows. For each window we summarize the feature activations using mean($\mu_q$) and standard deviation($\sigma_q$) of the across the channel dimension. The mean captures the aggregate activation of the window, while the standard deviation provides a measure of the variation within the window. These statistics provide a compact representation of both the features content and its variations for determining the routing coefficients. We construct the corresponding window token as \begin{math} t_q = \mu_q + 0.1\sigma_q, \end{math}. Where we use $0.1$ as a heuristic scaling factor to incorporate within-window variation without having the standard deviation term dominate the mean.  The resulting tokens are normalized across
their feature dimensions and processed using multi-head self-attention.

Given the set of window tokens $T$, the attention operation is written as \begin{math} H = \operatorname{MHA}(T,T,T). \end{math} The contextualized representation $H$ is then projected to five dimensions using a learned linear projection, \begin{math} L_q = W_{\mathrm{route}}H_q+b_{\mathrm{route}},
\end{math} where each dimension corresponds to one convolutional expert. Thus, the attention mechanism produces five routing logits for each spatial window, which are subsequently transformed into spatially varying expert weights. 

\subsubsection{Spatial Routing and Expert Aggregation}
The attention module produces five routing logits for each localized three-dimensional spatial window. These window-level logits are reshaped according to their corresponding three-dimensional window grid and interpolated to the spatial resolution of the feature representation, producing a dense routing field \begin{math} L \in \mathbb{R}^{5\times D\times H\times W}.
\end{math} Thus, routing decisions are derived from localized spatial windows rather than predicted independently at every voxel, while interpolation allows the resulting routing coefficients to vary continuously across the feature map.

Before computing the routing coefficients, the logits are normalized to control their spatial and expert-wise variation. The normalized logits are then converted into routing coefficients using a temperature-scaled softmax, \begin{equation}
w_k(p) = \frac{\exp(L_k(p)/\tau)} {\sum_{j=0}^{4}\exp(L_j(p)/\tau)},
\end{equation} where $\tau=0.8$ and $p$ denotes a spatial location. Consequently, the routing coefficients satisfy \begin{math}
\sum_{k=0}^{4} w_k(p)=1
\end{math} at every spatial location.

The five convolutional experts independently transform the input feature representation to produce \begin{math}
F_k=f_k(x).
\end{math} The final output of the adaptive encoder block is obtained by taking a spatially varying weighted combination of these expert outputs,
\begin{equation}
y(p)=\sum_{k=0}^{4}w_k(p)F_k(p).
\end{equation}
The resulting representation is subsequently processed by Group
Normalization and a SiLU activation. Unlike conventional convolution, where the same transformation is applied at every spatial location, the proposed formulation allows the effective convolutional transformation to
vary spatially through the learned routing field while keeping the parameters and structures of the individual experts fixed.

\subsection{Decoder}

The decoder progressively transforms the latent representation back to the spatial resolution of the input. It consists of three convolutional
blocks, with spatial upsampling between the first two blocks. As in the encoder, each block contains five heterogeneous convolutional experts.
Adaptive routing is applied only in the first decoder block, while the remaining decoder blocks use a uniform mixture of the five experts.

The first decoder block receives the latent representation and reduces the number of feature channels before applying the expert transformations.
For subsequent decoder blocks, the same heterogeneous expert bank is used without adaptive routing. Spatial upsampling is performed only in the in-plane dimensions, such that
\begin{math}
D,H,W \rightarrow D,2H,2W.
\end{math}

\subsubsection{Frequency Decomposition and Expert Transformations}

Before applying the decoder expert bank, we decompose the input feature
representation into low- and high-frequency components using a local
in-plane average filter,
\begin{math}
x_{\mathrm{low}}
=
\operatorname{AvgPool}_{1\times3\times3}(x),
\end{math}
and
\begin{math}
x_{\mathrm{high}}
=
x-x_{\mathrm{low}}.
\end{math}
The low- and high-frequency components are provided to separate pointwise experts, while the remaining experts operate directly on the feature representation. Table 1 shows the decoder experts used and their characteristics.

\subsubsection{Adaptive Decoder Routing}

In the first decoder block, the expert contributions are combined using spatially varying routing coefficients. Unlike the attention-based routing used in the deep encoder, the decoder routing coefficients are predicted directly from the feature representation using a lightweight convolutional routing network. The router consists of a $3\times3\times3$ convolution followed by a SiLU activation and a $1\times1\times1$ convolution that produces five routing logits at each
spatial location.

The logits are converted into routing coefficients using a softmax, \begin{equation} w_k(p)
= \frac{\exp(L_k(p))}
{\sum_{j=0}^{4}\exp(L_j(p))}.
\end{equation}
The expert outputs are then combined according to
\begin{math}
y(p)=\sum_{k=0}^{4}w_k(p)F_k(p).
\end{math}
For the remaining decoder blocks, the routing coefficients are fixed to
$1/5$ for all experts and spatial locations.

\subsubsection{Upsampling and Output Refining}
Following the first decoder block, the feature representation is upsampled by a factor of two in the in-plane dimensions while preserving the through-plane dimension. The subsequent decoder blocks further
transform the upsampled representation using the uniform heterogeneous expert mixture. Finally, an anisotropic output refinement head combines $1\times3\times3$ and $3\times1\times1$ convolutions to produce the single-channel reconstructed volume.

\section{Experiments}
\label{others}

We focus our analysis on whether spatial routing is associated with
differentiated behavior among the heterogeneous convolutional experts. We
examine the learned expert responses and routed contributions with respect
to observable properties of the input, including image structure and
frequency characteristics. We focus primarily on the decoder routing,
whose operation closer to the image space provides a more direct basis for
relating expert contributions to observable image structures. To
additionally characterize the behavior of the encoder routing, we provide
visualizations of its spatially varying expert contributions in
Appendix\ref{app:routing_visualization}.

We evaluate the proposed formulation on the IXI-T1~\citep{ixidataset}
dataset using an 80-10-10 train-validation-test split of 3D volumes. As a
reconstruction testbed, we compare the proposed model with the MONAI
framework's autoencoder~\citep{cardoso_monai_2022} and a three-dimensional
variant of the standard ViT~\citep{dosovitskiy_image_2021}. We first
characterize the responses of the individual experts and their routed
contributions, examining their relationships with image structure and
frequency. We then examine the behavior of spatial routing through
comparisons between adaptive and uniform expert aggregation, followed by
expert-removal and reduced-expert ablations. All models are trained for
20 epochs under the same reconstruction objective.

\subsection{Spatial Routing of Experts}
We first characterize the spatial behavior of the learned routing
mechanism by visualizing the expert contributions and measuring their
distribution across the test set. Specifically, we examine the mean and
standard deviation of the routing weights for each expert, as well as the
fraction of spatial locations at which each expert receives the highest
routing weight. These measurements characterize whether the learned
routing is spatially uniform or varies across inputs and locations, and
whether the resulting mixture is well described by hard expert assignment.

\begin{figure}[H]
\centering
\includegraphics[width=\columnwidth]{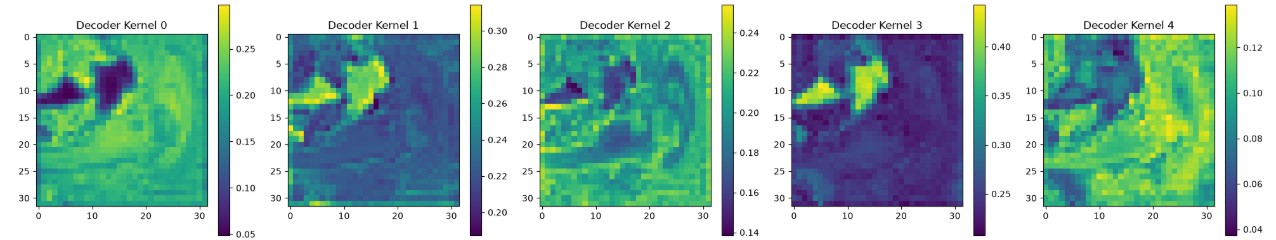}
\caption{Expert Routing Visualization}
\label{expert-vis}
\end{figure}

\begin{figure}[H]
    \centering

    \begin{subfigure}{0.49\columnwidth}
        \centering
        \includegraphics[width=0.65\linewidth]{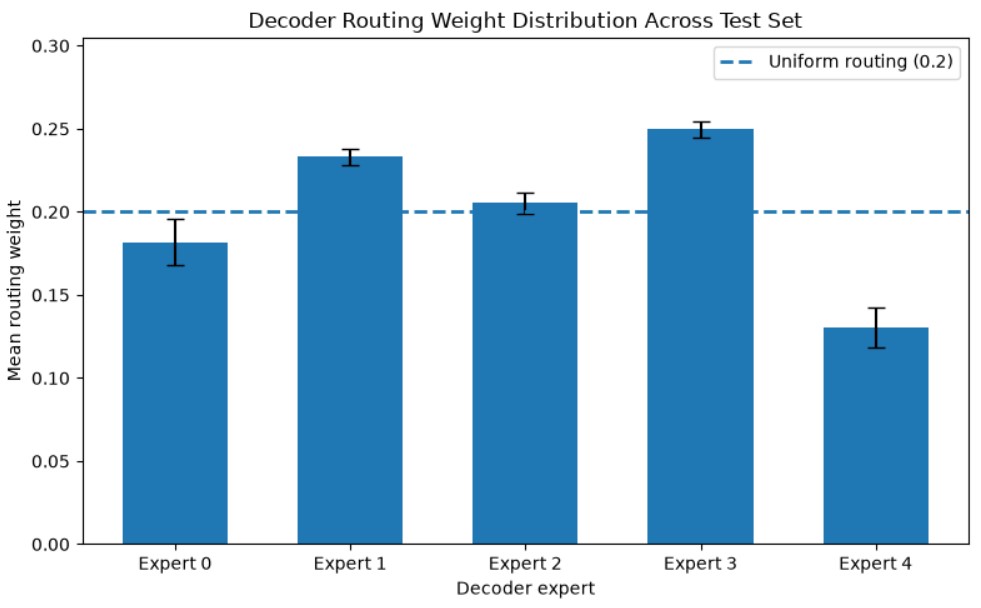}
        \caption{Routing contributions of different experts.}
        \label{fig:routing-contributions}
    \end{subfigure}
    \hfill
    \begin{subfigure}{0.49\columnwidth}
        \centering
        \includegraphics[width=0.65\linewidth]{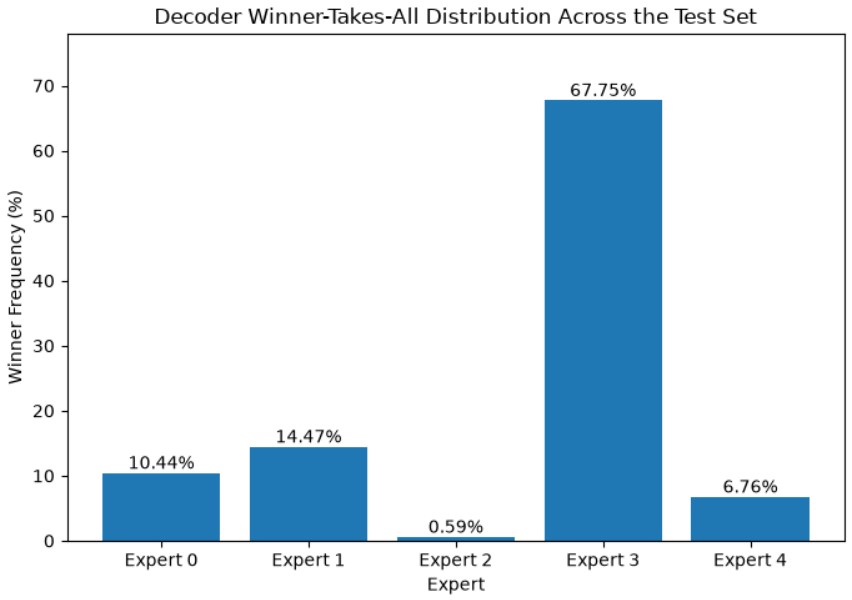}
        \caption{Winner-takes-all expert distribution.}
        \label{fig:wta-distribution}
    \end{subfigure}

    \caption{Analysis of expert routing behavior.}
    \label{fig:routing-analysis}
\end{figure}

\FloatBarrier

\textbf{Results.} Figure~\ref{expert-vis} visualizes the spatially varying routing weights of
the five experts for a representative test volume. The routing patterns
differ across experts and vary spatially within the volume, indicating that
the relative contribution of the experts is not determined by a fixed
global weighting. Additional visualizations of the encoder and
decoder routing maps across representative test volumes are provided in
Appendix~\ref{app:routing_visualization}.

\begin{wrapfigure}{r}{0.40\columnwidth}
    \centering
    \includegraphics[width=0.55\linewidth]{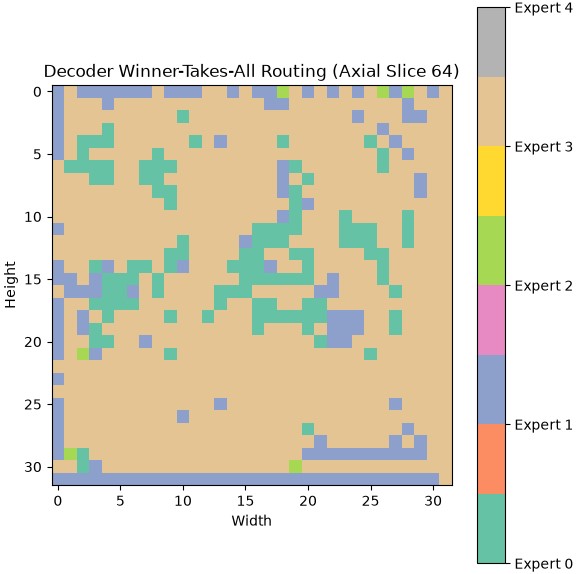}
    \caption{Winner-Takes-All visualization}
    \label{fig:wta_vis}
\end{wrapfigure}
Figure~\ref{fig:routing-contributions} reports the mean and standard
deviation of the routing weights across the test dataset. The non-zero
standard deviations indicate that the contribution assigned to each
expert varies across test volumes. Figure~\ref{fig:wta-distribution}
further reports Winner-Takes-All (WTA) dominance, defined as the fraction
of spatial locations for which each expert receives the highest routing
weight. For example, Expert~2 receives approximately $20\%$ of the mean routing
weight but is the dominant expert at only $0.59\%$ of spatial locations.
Conversely, another expert is the largest contributor at approximately
$68\%$ of locations. This does not imply hard expert assignment, since WTA
dominance considers only the identity of the largest weight at each
location, whereas the remaining experts may still receive substantial
weights. This is consistent with the high normalized routing entropy
reported in Table~\ref{tab:expert_ablation}, indicating that the overall
routing distribution remains soft. Thus, WTA dominance and routing entropy
capture complementary aspects of the routing behavior: the former
identifies the largest contributor, while the latter measures how
distributed the full mixture remains.

Figure~\ref{fig:wta_vis} visualizes the spatial distribution of the
dominant experts, further showing that the identity of the expert with the
largest routing weight varies across spatial regions of the volume.
Together, these observations show that the routing mechanism forms a
spatially varying, soft composition of the available convolutional
experts rather than assigning each spatial location to a single expert.
\FloatBarrier

\subsection{Structural and Frequency Dependence}

We characterize the relationship between expert responses, spatial routing,
and observable characteristics of the input through structural and
frequency analyses. We first compute structural maps from the input,
including gradient magnitude, in-plane gradient magnitude, through-plane
gradient magnitude, and Laplacian magnitude. We then measure the
correlation between these structural quantities and the response magnitude
of each expert, both before and after spatial routing. We additionally
characterize the frequency response of the individual experts using
controlled sinusoidal inputs with varying spatial frequency along a fixed
in-plane direction.

\begin{figure}[H]
    \centering

    \begin{subfigure}{0.49\columnwidth}
        \centering
        \includegraphics[width=0.8\linewidth]{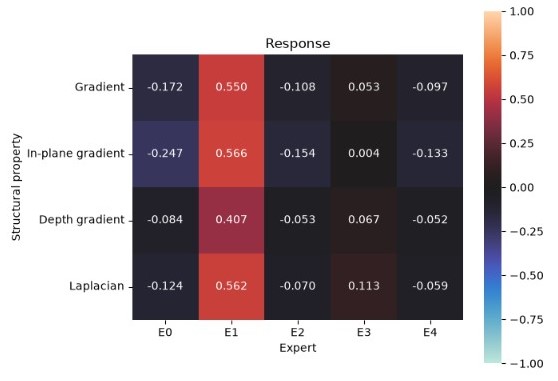}
        \caption{Correlations before Routing}
        \label{fig:unrouted}
    \end{subfigure}
    \hfill
    \begin{subfigure}{0.49\columnwidth}
        \centering
        \includegraphics[width=0.8\linewidth]{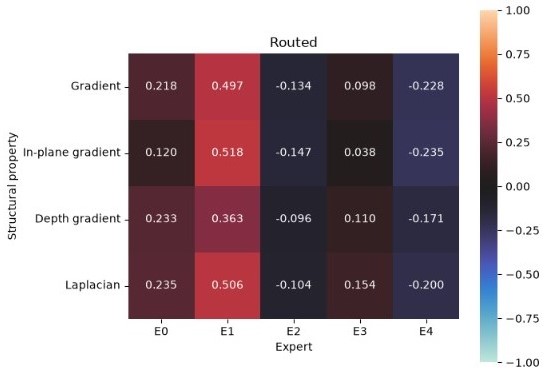}
        \caption{Correlations after Routing}
        \label{fig:routed}
    \end{subfigure}

    \caption{Heatmaps of correlations between experts and different structural highlighters before and after routing}
    \label{fig:routing-analysis}
\end{figure}

\textbf{Results.}
Figure~\ref{fig:unrouted} reports the correlations between the unrouted
expert responses and the structural measures, while
Figure~\ref{fig:routed} shows the corresponding correlations for the
routed contributions. For an expert $k$, we compute its response
magnitude as
\begin{equation}
A_k(p)
=
\sqrt{
\frac{1}{C}
\sum_{c=1}^{C} F_{k,c}(p)^2
},
\end{equation}
where $F_k$ denotes the output of the corresponding expert. We compare
the correlation between $A_k$ and each structural map with the correlation
obtained after weighting the response by the spatial routing coefficient,
$w_k(p)A_k(p)$.

The unrouted responses exhibit distinct correlation patterns across the
experts. In particular, Expert~1 exhibits the strongest positive
correlations across the four structural measures. Following spatial
routing, these correlation patterns change substantially. For example,
Expert~0 changes from negative correlations across the four measures to
positive correlations, while Expert~4 becomes more negatively associated
with the structural measures. Expert~1 remains positively associated with
the structural quantities, although the magnitude of its correlations is
reduced relative to the unrouted response. These observations show that
the spatial routing weights alter the observed structural associations of
the expert contributions rather than simply preserving the response
patterns of the underlying operators.

\begin{figure}[H]
    \centering

    \begin{subfigure}{0.49\columnwidth}
        \centering
        \includegraphics[width=0.8\linewidth]{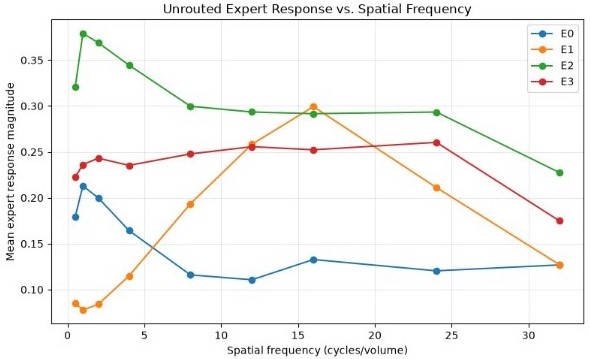}
        \caption{Frequency Raw Responses}
        \label{fig:freq-unrouted}
    \end{subfigure}
    \hfill
    \begin{subfigure}{0.49\columnwidth}
        \centering
        \includegraphics[width=0.8\linewidth]{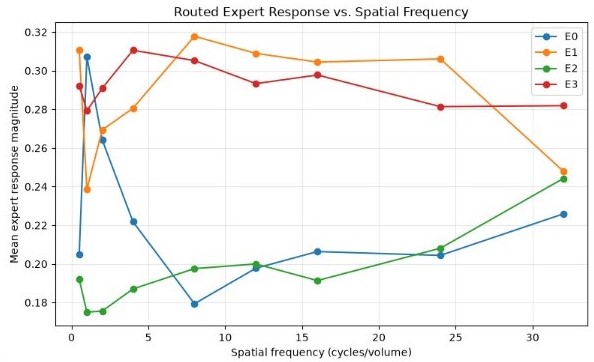}
        \caption{Frequency Routed Responses}
        \label{fig:freq-routed}
    \end{subfigure}

    \caption{Frequency characteristics of the raw and routed learned experts.}
    \label{fig:frequency-analysis}
\end{figure}

Figures~\ref{fig:freq-unrouted} and~\ref{fig:freq-routed} further
characterize the frequency-dependent behavior of the experts using
controlled sinusoidal inputs. The unrouted experts exhibit distinct
frequency response profiles, with differences in both response magnitude
and variation across spatial frequencies. After spatial routing, the
resulting expert contributions exhibit different frequency-dependent
profiles, with the relative contributions becoming more similar over
parts of the frequency range. Thus, the individual operators exhibit
systematically different frequency responses, while spatial routing
modulates their relative contributions as the input frequency changes.

Together, the structural and frequency analyses show that the heterogeneous
experts exhibit differentiated response characteristics and that spatial
routing changes their relative contributions in relation to observable
properties of the input. These results provide evidence consistent with
functional specialization among the heterogeneous convolutional experts.

\subsection{Ablation studies}

We assess the role of spatial routing and expert composition through a
series of controlled ablation studies. We compare the full five-expert
configuration with reduced expert banks to examine how changing the
available expert composition affects the similarity of expert responses
and the resulting routing behavior. For each configuration, we measure
the mean absolute pairwise correlation between expert response maps as a
measure of response redundancy, together with the normalized routing
entropy and mean routing usage of the individual experts.

Additional ablation and characterization experiments are provided in the
appendix \ref{app:additional_analysis}. These include comparisons of encoder- and decoder-side routing,
structural correlations between expert responses and input properties,
frequency-response analyses of the individual experts and their routed
contributions, and reconstruction metrics across different expert
configurations. These analyses provide additional characterization of the
learned expert composition beyond the response redundancy and routing
statistics presented here.

\textbf{Results.}
Table~\ref{tab:expert_ablation} summarizes the response redundancy,
normalized routing entropy, and expert usage across the different expert
configurations. Changing the composition of the expert bank substantially
alters both the similarity of expert responses and their routing
distributions. In particular, removing $E_1$ increases the mean absolute
response correlation from $0.60$ to $0.88$, indicating substantially
greater similarity among the remaining expert responses. In contrast,
the $E_0,E_3,E_4$ configuration exhibits a much lower response
correlation of $0.08$, demonstrating that different expert compositions
can produce markedly different levels of response redundancy.


\begin{table}[H]
    \centering
    \caption{Expert composition ablation based on response redundancy,
    normalized routing entropy, and mean expert usage. A dash indicates
    that the corresponding expert is removed from the configuration.}
    \label{tab:expert_ablation}
    \begin{tabular}{lccrrrrr}
        \toprule
        Configuration &
        Response Redundancy &
        Norm. Entropy &
        E0 & E1 & E2 & E3 & E4 \\
        \midrule
        5E &
        0.6027 & 0.9573 &
        0.182 & 0.233 & 0.205 & 0.250 & 0.130 \\

        $-E_0$ &
        0.5542 & 0.9542 &
        -- & 0.288 & 0.220 & 0.282 & 0.210 \\

        $-E_1$ &
        0.8854 & 0.9688 &
        0.239 & -- & 0.309 & 0.209 & 0.243 \\

        $-E_2$ &
        0.5517 & 0.9599 &
        0.261 & 0.323 & -- & 0.170 & 0.246 \\

        $-E_3$ &
        0.5215 & 0.979 &
        0.207 & 0.321 & 0.229 & -- & 0.2424 \\

        $-E_4$ &
        0.5259 & 0.9627 &
        0.193 & 0.315 & 0.197 & 0.295 & -- \\

        $-(E_0,E_4)$ &
        0.4423 & 0.9808 &
        -- & 0.311 & 0.296 & 0.393  & -- \\

        $-(E_0,E_3,E_4)$ &
        0.0781 & 0.9593 &
        -- & 0.566 & 0.434 & -- & -- \\
        \bottomrule
    \end{tabular}
\end{table}
\FloatBarrier

The routing statistics further show that the full five-expert model
retains a soft mixture of experts, with a normalized routing entropy of
$0.957$. Expert usage is nevertheless non-uniform, ranging from $0.130$
for $E_4$ to $0.250$ for $E_3$, while the spatial variance of the routing
weights indicates that the contribution of individual experts also varies
across the feature map. The reduced expert configurations exhibit
corresponding changes in their routing distributions. For example,
removing $E_0$ substantially increases the spatial variance of the
routing weight associated with $E_3$, while removing $E_1$ produces a
higher normalized routing entropy of $0.969$.

Together, these results show that changing the available expert set
reorganizes both the response similarity of the remaining experts and the
distribution of their spatial contributions. Thus, the learned expert
composition depends on the set of operators available to the model,
while retaining the overall behavior of a soft, spatially varying
mixture of experts.

\section{Conclusion}
\label{sec:conclusion}

We presented a spatially adaptive convolutional formulation that combines
a fixed bank of structurally heterogeneous three-dimensional convolutional
operators through spatially varying routing. Rather than modifying the
parameters of individual convolutional kernels, the proposed formulation
retains fixed expert transformations while adapting their relative
contributions across the spatial extent of the feature map.

We evaluated the formulation on three-dimensional MRI reconstruction and
used this setting to characterize the behavior of the resulting experts.
The individual experts exhibit systematically different response
characteristics with respect to image structure and spatial frequency,
while the routing mechanism produces a non-uniform, spatially varying
mixture of their contributions. Structural correlation and frequency
analyses further show that routing changes the observed associations
between individual expert contributions and characteristics of the input.
Expert-composition ablations additionally demonstrate that changing the
available operator set reorganizes both response similarity and routing
behavior. Together, these results provide evidence of differentiated
expert behavior that is consistent with functional specialization among
heterogeneous convolutional operators, while retaining a soft,
compositional mixture rather than enforcing hard expert assignment.

These results suggest that spatial adaptation can be achieved by
controlling the composition of fixed convolutional transformations,
providing an alternative to approaches that directly modify convolutional
parameters. Future work could investigate more expressive routing
mechanisms and alternative expert designs, as well as whether the observed
expert differentiation provides useful representations for downstream
medical imaging tasks such as classification and segmentation. Further
investigation could also explore the application of the proposed
formulation to other three-dimensional imaging tasks and architectures.

\subsection*{AI use statement}

In this work, we used generative AI tools for research ideation and
hypothesis refinement, development and refinement of the conceptual
framework, formulation and development of mathematical formulations and
proofs, design and analysis of experiments, implementation and debugging
of methods, and interpretation of experimental results. We also used
generative AI tools for literature search and analysis, brainstorming,
suggesting experimental analyses and parameters, drafting and editing
parts of the manuscript, improving readability and organization, and
assisting with software code.

We did not use generative AI tools to generate experimental data or
experimental results. All AI-assisted mathematical formulations and
proofs were reviewed and independently verified by the authors. AI-assisted
code was tested against the actual experimental implementations, and
AI-assisted literature suggestions and claims were independently checked
against the relevant sources. AI-assisted manuscript text was reviewed
and revised by the authors. Tasks involving translation, qualitative or
thematic data analysis, and synthetic dataset generation were not
applicable to this work. The authors take full responsibility for the
final content of this work, including all text, claims, analyses, code,
mathematical formulations, proofs, and other artifacts produced with the
aid of generative AI.

\subsection*{Ethics statement}

Our experiments use the publicly available IXI-T1 dataset, which contains
MRI scans collected from healthy subjects at three hospitals in London as
part of the IXI (Information eXtraction from Images) project. The dataset
is publicly released under the Creative Commons Attribution-ShareAlike 3.0
license. The specific image files used in our experiments contain only the
MRI volumes and do not include demographic or clinical metadata. No new
human-subject data were collected for this study, and the authors did not
recruit or interact with participants. We used the publicly released data
solely for computational research in accordance with the applicable terms
of use. The IXI dataset documentation does not provide a specific
institutional ethics approval number or detailed participant-consent
information; accordingly, we do not make additional claims regarding the
ethics approval or consent procedures of the original data collection.
No clinical decisions, diagnoses, or interventions are made using the
resulting models, and the experiments are not intended to provide clinical
predictions for individual subjects.

\subsection*{Reproducibility statement}

Detailed information on the model architecture, expert configurations,
routing mechanism, data preprocessing, training procedure, evaluation
protocol, and experimental settings is provided in appendix \ref{app:experimental}. All experiments were conducted on an NVIDIA RTX A5000 GPU.
Random seeds are controlled for experiments involving multiple
initializations, and seed-level variability is reported where applicable.
Source code, configuration files, and scripts required to reproduce the
reported experiments will be made publicly available upon publication.



\bibliography{iclr2027_conference}
\bibliographystyle{iclr2027_conference}

\appendix
\section{Mathematical Formulation}

\label{app:mathematical_formulation}

This appendix provides the mathematical formulation of the proposed
spatially adaptive convolution, including the heterogeneous expert
aggregation, attention-based encoder routing, convolutional decoder
routing, and the structural analysis used to characterize expert
contributions.

\subsection{Spatially Adaptive Expert Convolution}
\label{app:spatial_adaptive_conv}

Let
\(
X \in \mathbb{R}^{C \times D \times H \times W}
\)
denote an input feature map and let
\(
\mathcal{F} = \{f_k\}_{k=1}^{K}
\)
denote a bank of $K$ heterogeneous convolutional experts. Each expert
produces an output feature map

\begin{equation}
F_k(p) = f_k(X)(p),
\end{equation}

where $p$ denotes a spatial location. A spatial router produces a
routing vector

\begin{equation}
\mathbf{w}(p)
=
[w_1(p),\ldots,w_K(p)],
\end{equation}

subject to

\begin{equation}
w_k(p) \geq 0,
\qquad
\sum_{k=1}^{K} w_k(p) = 1.
\end{equation}

The output of the spatially adaptive convolution is given by

\begin{equation}
\boxed{
Y(p)
=
\sum_{k=1}^{K}
w_k(p)F_k(p)
}
\label{eq:adaptive_conv}
\end{equation}

where the expert parameters remain fixed after training and the spatial
adaptation is achieved through the spatially varying coefficients
$w_k(p)$.

For linear convolutional experts, an individual expert can be written
as

\begin{equation}
F_k(p)
=
\sum_{\delta \in \Omega_k}
K_k(\delta)X(p+\delta),
\end{equation}

where $K_k$ denotes the kernel of expert $k$ and $\Omega_k$ its receptive
field. Substituting this expression into Eq.~\ref{eq:adaptive_conv} gives

\begin{equation}
Y(p)
=
\sum_k
w_k(p)
\sum_{\delta \in \Omega_k}
K_k(\delta)X(p+\delta).
\end{equation}

This can be expressed using an effective spatially varying kernel as

\begin{equation}
Y(p)
=
\sum_{\delta}
K_{\mathrm{eff}}(p,\delta)
X(p+\delta),
\end{equation}

where

\begin{equation}
\boxed{
K_{\mathrm{eff}}(p,\delta)
=
\sum_k
w_k(p)K_k(\delta)
}
\label{eq:effective_kernel}
\end{equation}

Thus, the effective transformation can vary with spatial position
through the routing weights, while the individual expert kernels
$K_k$ remain fixed.

\subsection{Attention-Based Encoder Routing}
\label{app:encoder_routing}

The encoder routing mechanism derives spatially varying expert weights
from localized feature windows. Given an input feature map $X$, the
feature map is partitioned into non-overlapping three-dimensional
windows. For a spatial position $r$ within window $q$, the channel-wise
mean and standard deviation are computed as

\begin{equation}
\mu_q(r)
=
\frac{1}{C}
\sum_{c=1}^{C}
X_q(r,c),
\end{equation}

\begin{equation}
\sigma_q(r)
=
\sqrt{
\frac{1}{C}
\sum_{c=1}^{C}
\left(
X_q(r,c)-\mu_q(r)
\right)^2
}.
\end{equation}

The statistics are combined to form a compact routing descriptor

\begin{equation}
t_q(r)
=
\mu_q(r)
+
\lambda_{\sigma}\sigma_q(r),
\label{eq:routing_token}
\end{equation}

where $\lambda_{\sigma}=0.1$. The resulting descriptors are normalized
and arranged as a sequence of spatial tokens. Multi-head self-attention
is then applied to model interactions between the localized windows.

For a token matrix $T$, the query, key, and value representations are

\begin{equation}
Q = TW_Q,
\qquad
K = TW_K,
\qquad
V = TW_V.
\end{equation}

The attention operation is given by

\begin{equation}
A
=
\operatorname{softmax}
\left(
\frac{QK^{\top}}{\sqrt{d}}
\right),
\end{equation}

followed by

\begin{equation}
T_{\mathrm{attn}}
=
AV.
\end{equation}

The attended tokens are projected to $K$ expert logits,

\begin{equation}
L_q
=
T_{\mathrm{attn}}W_R+b_R,
\qquad
L_q\in\mathbb{R}^{K},
\end{equation}

where each window therefore produces one routing logit for each expert.
The window-level logits are reshaped into their spatial window
arrangement and interpolated to obtain dense spatial logits
$L_k(p)$.

The logits are normalized across experts at each spatial location:

\begin{equation}
\tilde{L}_k(p)
=
\frac{
L_k(p)-\mu_L(p)
}{
\sigma_L(p)+\epsilon
},
\end{equation}

where

\begin{equation}
\mu_L(p)
=
\frac{1}{K}
\sum_{k=1}^{K}L_k(p)
\end{equation}

and

\begin{equation}
\sigma_L(p)
=
\operatorname{Std}_{k}
\left(
L_k(p)
\right).
\end{equation}

During training, a small amount of Gaussian noise is added to the
normalized logits. The final routing weights are obtained using a
temperature-scaled softmax:

\begin{equation}
\boxed{
w_k(p)
=
\frac{
\exp\left(
\tilde{L}_k(p)/\tau
\right)
}{
\sum_{j=1}^{K}
\exp\left(
\tilde{L}_j(p)/\tau
\right)
}
}
\label{eq:attention_routing}
\end{equation}

where $\tau=0.8$ is the routing temperature. The resulting weights form
a dense spatial routing field that is used in Eq.~\ref{eq:adaptive_conv}
to combine the heterogeneous experts.

\subsection{Convolutional Decoder Routing}
\label{app:decoder_routing}

The decoder employs a lightweight convolutional router to produce
spatially varying expert weights directly from the decoder feature map.
Given a decoder feature map $X$, the intermediate routing representation
is computed as

\begin{equation}
H
=
\operatorname{SiLU}
\left(
\operatorname{Conv}_{3\times3\times3}(X)
\right).
\end{equation}

The intermediate representation is then projected to $K$ spatial
routing logits using a pointwise convolution:

\begin{equation}
L
=
\operatorname{Conv}_{1\times1\times1}(H),
\qquad
L\in
\mathbb{R}^{K\times D\times H\times W}.
\end{equation}

The routing weights are obtained independently at each spatial
location using a softmax over the expert dimension:

\begin{equation}
\boxed{
w_k(p)
=
\frac{\exp(L_k(p))}
{\sum_{j=1}^{K}\exp(L_j(p))}
}
\label{eq:decoder_routing}
\end{equation}

The decoder output is subsequently formed using the same spatial expert
aggregation defined in Eq.~\ref{eq:adaptive_conv}.

The encoder and decoder therefore share the same expert-composition
formulation while employing different routing mechanisms. The encoder
uses attention over localized windows to derive its routing fields,
whereas the decoder uses a lightweight convolutional router to directly
predict dense spatial logits.

\subsection{Uniform and Adaptive Expert Aggregation}
\label{app:uniform_adaptive}

To isolate the effect of spatial routing, we compare adaptive expert
aggregation against a uniform aggregation of the same heterogeneous
expert bank. For the uniform configuration, all experts receive equal
weight at every spatial location:

\begin{equation}
\boxed{
w_k(p)
=
\frac{1}{K}
}
\label{eq:uniform_weights}
\end{equation}

and therefore

\begin{equation}
Y_{\mathrm{uniform}}(p)
=
\frac{1}{K}
\sum_{k=1}^{K}
F_k(p).
\end{equation}

In contrast, the adaptive configuration uses spatially varying routing
weights:

\begin{equation}
Y_{\mathrm{adaptive}}(p)
=
\sum_{k=1}^{K}
w_k(p)F_k(p).
\end{equation}

Thus, the comparison between the uniform and adaptive configurations
keeps the heterogeneous expert transformations fixed while changing
only how their contributions are composed spatially.

\subsection{Structural Analysis of Expert Contributions}
\label{app:structural_analysis}

To characterize the relationship between expert responses and image
structure, we first compute the response magnitude of each expert.
For expert $k$, this is defined as

\begin{equation}
A_k(p)
=
\sqrt{
\frac{1}{C}
\sum_{c=1}^{C}
F_{k,c}(p)^2
}.
\label{eq:expert_response}
\end{equation}

The corresponding routed contribution magnitude is defined as

\begin{equation}
\boxed{
C_k(p)
=
w_k(p)A_k(p)
}
\label{eq:routed_contribution}
\end{equation}

where $w_k(p)$ is the spatial routing weight. Note that the actual
network output remains the signed expert aggregation in
Eq.~\ref{eq:adaptive_conv}; Eq.~\ref{eq:routed_contribution} is used only
for analyzing the magnitude of each expert's routed contribution.

Given a structural map $S(p)$, such as gradient magnitude, in-plane
gradient magnitude, through-plane gradient magnitude, or Laplacian
magnitude, we measure its linear association with each expert response
using the Pearson correlation coefficient:

\begin{equation}
\rho_k^{\mathrm{raw}}
=
\operatorname{Corr}
\left(
A_k(p),S(p)
\right),
\end{equation}

and, for the routed contribution,

\begin{equation}
\boxed{
\rho_k^{\mathrm{routed}}
=
\operatorname{Corr}
\left(
C_k(p),S(p)
\right).
}
\label{eq:structural_corr}
\end{equation}

These correlations are used to characterize associations between expert
responses and structural properties of the input, rather than to infer
a causal relationship between routing and image structure.

\subsection{Routing Entropy}
\label{app:routing_entropy}

To quantify the concentration of the spatial routing distribution, we
compute the entropy of the routing weights at each spatial location:

\begin{equation}
H(p)
=
-\sum_{k=1}^{K}
w_k(p)\log w_k(p).
\label{eq:routing_entropy}
\end{equation}

Since the maximum entropy of a distribution over $K$ experts is
$\log K$, we use the normalized routing entropy

\begin{equation}
\boxed{
H_{\mathrm{norm}}(p)
=
\frac{
-\sum_{k=1}^{K}
w_k(p)\log w_k(p)
}{
\log K
}
}
\label{eq:normalized_routing_entropy}
\end{equation}

such that

\begin{equation}
0\leq H_{\mathrm{norm}}(p)\leq1.
\end{equation}

Values close to $1$ indicate approximately uniform expert usage,
whereas values close to $0$ indicate concentrated routing toward a
small number of experts. We use this measure to characterize the degree
of spatial selectivity in the routing fields, including those produced
by the encoder attention router.

\section{Implementation PseudoCode}

In this appendix, algorithm \ref{alg:attention_encoder} and algorithm \ref{alg:decoder_block} provide the implementation psuedocode for the encoder and decoder of our model respectively.

\begin{algorithm}
\caption{Attention-Routed Encoder Block}
\label{alg:attention_encoder}
\begin{algorithmic}[1]

\Require Input feature map $x\in\mathbb{R}^{C\times D\times H\times W}$
\Ensure Output feature map $y$

\State $x_{\mathrm{HF}}\gets
\operatorname{clip}(x-\operatorname{AvgPool}_{3\times3\times3}(x),-3,3)$
\State $x_{\mathrm{route}}\gets
\operatorname{ReduceChannels}(\operatorname{Center}_{DHW}(
\operatorname{Downsample}_{H,W}(
\operatorname{Normalize}_{DHW}(x)+0.5x_{\mathrm{HF}})))$

\State $x_{\mathrm{HF}}^r\gets
x_{\mathrm{route}}-\operatorname{AvgPool}_{3\times3\times3}(x_{\mathrm{route}})$
\State $x_{\mathrm{route}}\gets
\operatorname{Normalize}_{DHW}(x_{\mathrm{route}})
+0.5\operatorname{Normalize}_{DHW}(x_{\mathrm{HF}}^r)$

\State $T\gets\operatorname{MHA}(
\operatorname{WindowTokenize}(x_{\mathrm{route}}))$
\State $L\gets\operatorname{InterpolateToFeatureResolution}(
\operatorname{ReshapeToWindowGrid}(\operatorname{Linear}(T,K)))$

\State $\mu_L(p)\gets\frac{1}{K}\sum_{k=0}^{K-1}L_k(p)$
\State $\sigma_L(p)\gets\operatorname{Std}_{k}(L_k(p))$

\For{$k=0,\ldots,K-1$}
    \State $\widetilde L_k(p)\gets
    \frac{L_k(p)-\mu_L(p)}{\sigma_L(p)+\epsilon}$
\EndFor

\If{training}
    \State $\widetilde L\gets\widetilde L+0.01\mathcal{N}(0,I)$
\EndIf
\State $W\gets\operatorname{Softmax}(\widetilde L/0.8)$

\For{$k=0,\ldots,K-1$}
    \State $F_k\gets E_k(x)$
\EndFor
\State $y\gets\operatorname{SiLU}(\operatorname{GroupNorm}(
\sum_{k=0}^{K-1}W_k\odot F_k))$

\State \Return $y$
\end{algorithmic}
\end{algorithm}

\begin{algorithm}
\caption{Decoder Block}
\label{alg:decoder_block}
\begin{algorithmic}[1]

\Require Input feature map $x\in\mathbb{R}^{C_{\mathrm{in}}\times D\times H\times W}$
\Ensure Output feature map $y$

\State $x\gets\operatorname{Conv}_{1\times1\times1}(x)$
\State $x_{\mathrm{low}}\gets\operatorname{AvgPool}_{1\times3\times3}(x)$
\State $x_{\mathrm{high}}\gets x-x_{\mathrm{low}}$

\For{$k=0,\ldots,4$}
    \State $F_k\gets E_k(x,x_{\mathrm{low}},x_{\mathrm{high}})$
\EndFor

\If{first decoder block}
    \State $W\gets\operatorname{Softmax}(
    \operatorname{Conv}_{1\times1\times1}(
    \operatorname{SiLU}(\operatorname{Conv}_{3\times3\times3}(x))))$
\Else
    \State $W_k\gets 1/5,\quad k=0,\ldots,4$
\EndIf

\State $y\gets\displaystyle\sum_{k=0}^{4}W_k\odot F_k$
\State $y\gets\operatorname{SiLU}(\operatorname{GroupNorm}(
\operatorname{Conv}_{1\times1\times1}(y)))$

\If{upsampling is enabled}
    \State $y\gets\operatorname{NearestUpsample}_{H,W}(y,2)$
\EndIf

\State \Return $y$

\end{algorithmic}
\end{algorithm}


\section{Additional Ablation and Analysis}
\label{app:additional_analysis}

This appendix provides additional experiments and visualizations
supporting the analysis presented in the main paper. We first report
reconstruction results for the different expert configurations, followed
by detailed analyses of expert composition, spatial routing, structural
associations, and frequency-dependent behavior. We additionally provide
qualitative visualizations of the encoder and decoder routing fields.

\subsection{Reconstruction and Performance Metrics}

We evaluate reconstruction quality using mean MSE, PSNR, and SSIM across the test dataset. To characterize the computational requirements of each model, we additionally report the number of trainable parameters, peak VRAM usage, and inference time.

\textbf{Results} Table \ref{tab:reconstruction-results} reports mean reconstruction metrics across the test dataset. Our model achieves higher reconstruction fidelity than both baseline models across the evaluated reconstruction metrics. Table \ref{tab:model-comparison} reports the corresponding model's performance characteristics. Our model uses 56.9\% and 87.0\% fewer parameters than the convolutional and attention-based baselines, respectively, while requiring higher peak VRAM and observing longer inference times.

\begin{table}[H]
\caption{Mean Reconstruction performance comparison for different models across the test dataset. Lower MSE and higher PSNR and SSIM indicate better performance.}
\label{tab:reconstruction-results}
\begin{center}
\begin{tabular}{lccc}
\multicolumn{1}{c}{\bf Method} &
\multicolumn{1}{c}{\bf MSE} &
\multicolumn{1}{c}{\bf PSNR (dB)} &
\multicolumn{1}{c}{\bf SSIM} \\
\hline
Ours  & \bfseries 0.00147 & \bfseries 29.04 & \bfseries 0.955 \\
MONAI & 0.00412 & 24.05 & 0.869 \\
ViT   & 0.00424 & 24.00 & 0.877 \\
\end{tabular}
\end{center}
\end{table}

\begin{table}[H]
\caption{Comparison of model complexity, memory usage, inference time, and high-resolution (HR) reconstruction quality.}
\label{tab:model-comparison}
\begin{center}
\begin{tabular}{lccc}
\multicolumn{1}{c}{\bf Metric} &
\multicolumn{1}{c}{\bf Ours} &
\multicolumn{1}{c}{\bf MONAI} &
\multicolumn{1}{c}{\bf ViT} \\
\hline
Parameters & 1.293 M & 3.003 M & 9.925 M \\
Peak VRAM  & 2.276 GB & 0.313 GB & 0.794 GB \\
Inference Time & 347.79 ms & 26.35 ms & 80.00 ms \\
PSNR    & \bfseries 29.04 dB & 24.05 dB & 24.00 dB \\
\end{tabular}
\end{center}
\end{table}

\FloatBarrier

\begin{figure}[H]
\begin{center}
\includegraphics[width=0.98\columnwidth]{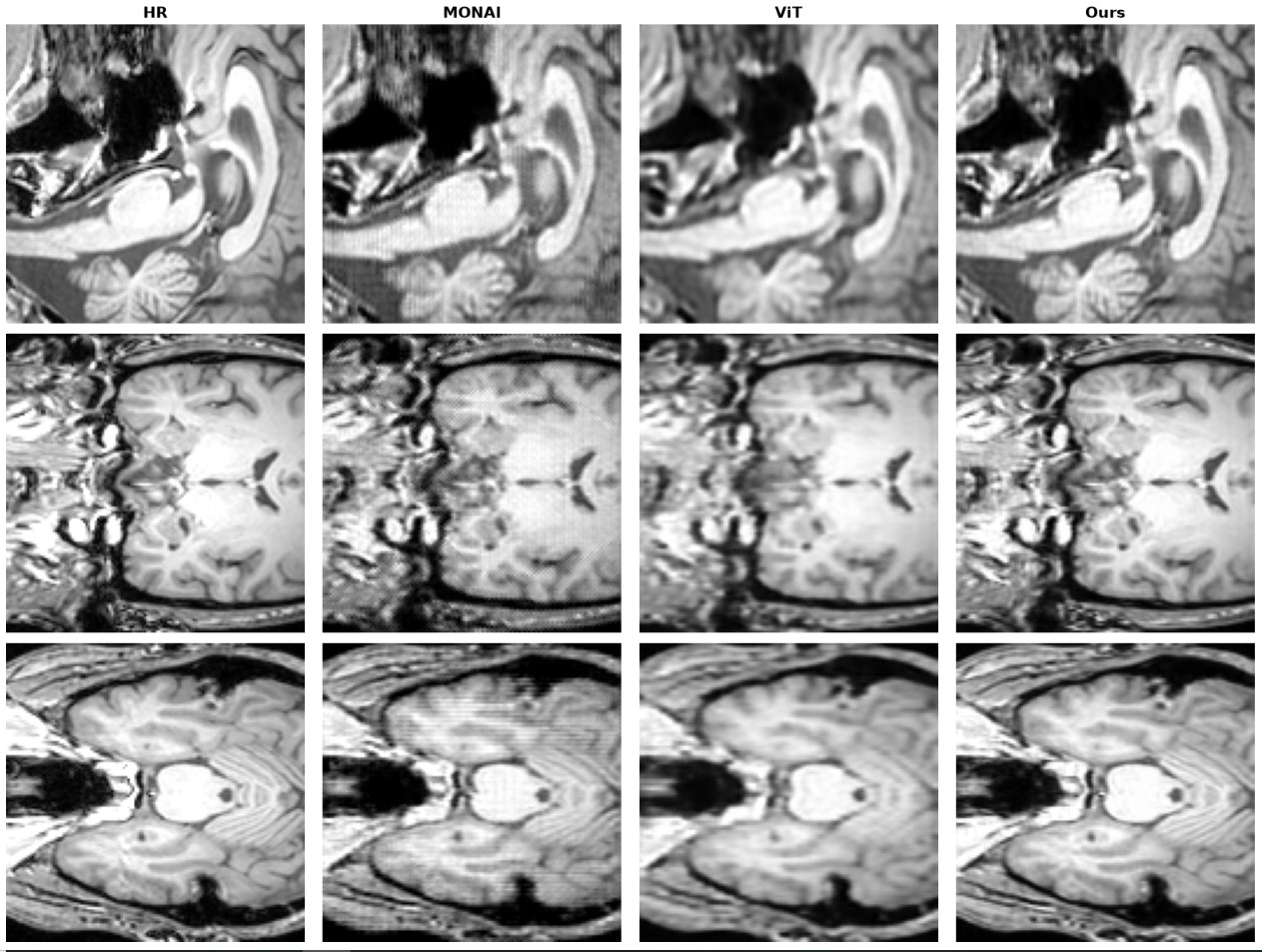}
\end{center}
\caption{Reconstructions of Different Models and Ground Truth Image}
\label{recon}
\end{figure}

\subsection{Qualitative Visualization of Encoder and Decoder Routing}
\label{app:routing_visualization}

\begin{figure}[H]
    \centering
    \includegraphics[width=0.98\linewidth]{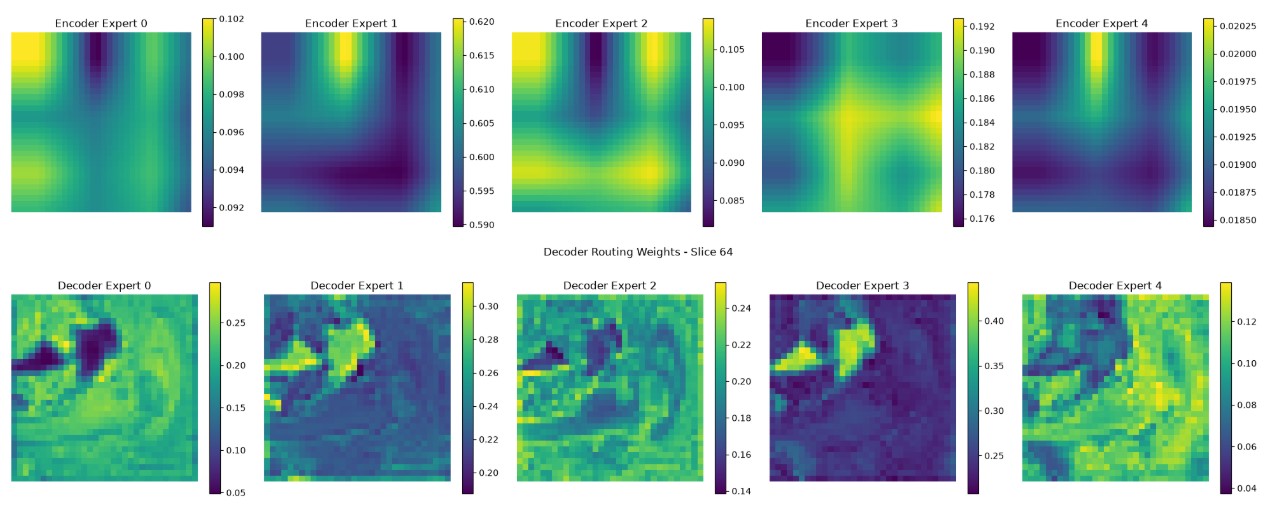}
    \caption{Representative encoder and decoder routing weights for a
    central axial slice. Each map shows the spatial contribution assigned
    to one expert. The encoder and decoder exhibit spatially varying
    routing patterns across the feature map.}
    \label{fig:encoder_decoder_routing}
\end{figure}

Figure~\ref{fig:encoder_decoder_routing} visualizes the spatial routing
weights produced by the encoder and decoder routing mechanisms for a
representative axial slice. The encoder and decoder produce distinct
spatial routing patterns across the five experts, with different experts
receiving higher weights in different regions of the feature map.

The visualizations illustrate that routing weights vary spatially rather
than remaining constant across the feature map. Different experts exhibit
different spatial patterns, providing a qualitative view of the
soft spatial composition analyzed quantitatively in the preceding
experiments.

\subsection{Reconstruction Ablations}
\label{app:reconstruction_ablation}

We first evaluate how expert composition and spatial routing affect
reconstruction quality. Table~\ref{tab:ablation_results} reports
the reconstruction performance of the full five-expert model, its
uniform-routing counterpart, individual expert configurations, and
selected reduced expert banks.

\begin{table}[H]
\centering
\caption{Mean reconstruction performance across the test set.}
\label{tab:ablation_results}
\begin{tabular}{lccc p{4.2cm}}
\toprule
Configuration & MSE $\downarrow$ & PSNR $\uparrow$ (dB) & SSIM $\uparrow$ & Description \\
\midrule
Adaptive 5 Experts 
    & 0.001470 & 29.04 & 0.9550 
    & Full expert bank with spatially adaptive routing \\

Uniform 5 Experts 
    & 0.001368 & 28.84 & 0.9586 
    & Full expert bank with uniform expert aggregation \\

$-E_0$ 
    & 0.001129 & 29.68 & 0.9651 
    & Leave-one-out model without $E_0$ \\

$-E_1$ 
    & 0.001561 & 28.25 & 0.9534 
    & Leave-one-out model without $E_1$ \\

$-E_2$ 
    & 0.003430 & 24.87 & 0.8968 
    & Leave-one-out model without $E_2$ \\

$-E_3$ 
    & 0.001121 & 29.64 & 0.9647 
    & Leave-one-out model without $E_3$ \\

$-E_4$ 
    & 0.001528 & 28.28 & 0.9551 
    & Leave-one-out model without $E_4$ \\

$-(E_0,E_3)$
    & 0.001148 & 29.54 & 0.9397 
    & Adaptive routing over $E_1,E_2$ and $E_4$ \\

$-(E_0,E_3,E_4)$
    & 0.001266 & 29.14 & 0.9611 
    & Adaptive routing over $E_1$ and $E_2$ \\

$E_2$ 
    & 0.001306 & 29.14 & 0.9593 
    & Single-expert model using only $E_2$ \\

\bottomrule
\end{tabular}
\end{table}

The reconstruction results show that performance is not monotonic with
the number of experts. The adaptive five-expert model improves over its
uniform counterpart, while several reduced expert configurations achieve
higher reconstruction quality. In particular, removing $E_2$ produces a
substantial degradation, whereas removing $E_0$ or $E_3$ results in
similar or higher reconstruction quality than the full five-expert
configuration. These results motivate treating expert composition as an
important factor in the behavior of the model rather than interpreting
the number of experts alone as a determinant of reconstruction quality.
The reconstruction results are therefore used primarily as supporting
evidence, while the remaining analyses focus on the specialization and
routing behavior of the experts.

\subsection{Spatial Routing Behavior}
\label{app:routing_behavior}

To further characterize the spatial behavior of the routing mechanism,
we measure the mean routing usage and spatial variance of each expert.
The mean routing usage measures the average contribution assigned to each
expert across the feature map, while the spatial variance measures how
strongly that contribution changes across spatial locations.

\begin{figure*}[t]
    \centering

    \begin{subfigure}{0.13\linewidth}
        \centering
        \includegraphics[width=\linewidth]{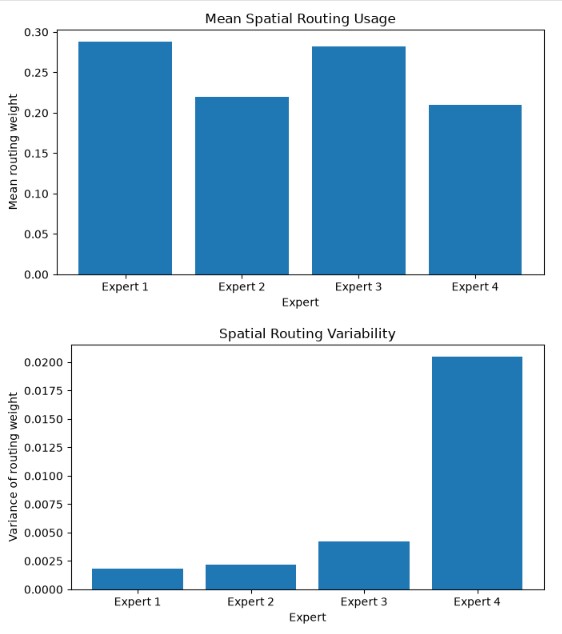}
        \caption{$E_0$}
        \label{fig:e0_freq}
    \end{subfigure}
    \hfill
    \begin{subfigure}{0.13\linewidth}
        \centering
        \includegraphics[width=\linewidth]{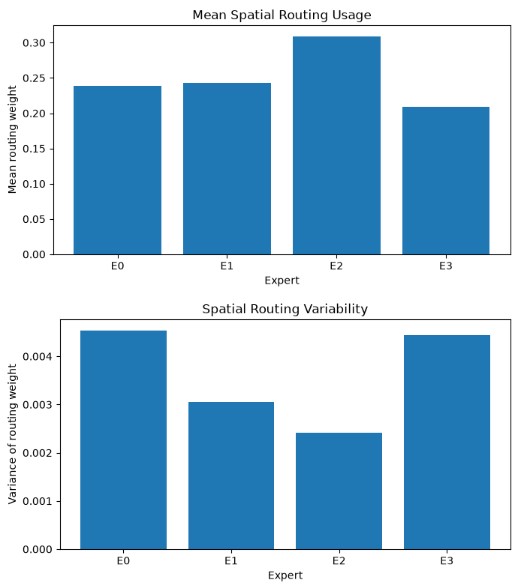}
        \caption{$E_1$}
        \label{fig:e1_corr}
    \end{subfigure}
    \hfill
    \begin{subfigure}{0.13\linewidth}
        \centering
        \includegraphics[width=\linewidth]{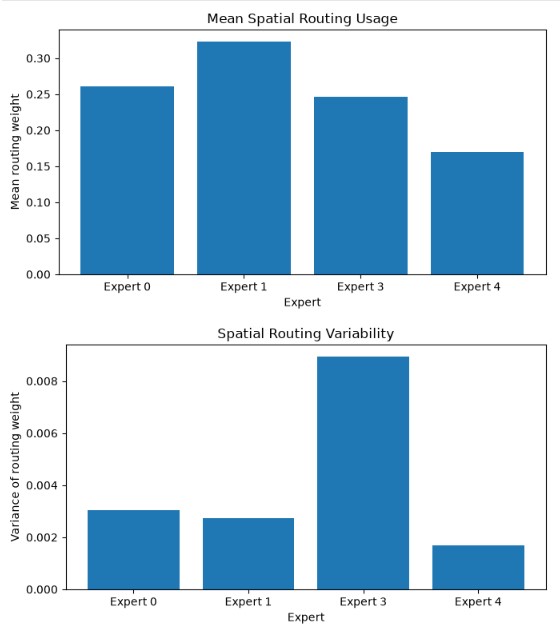}
        \caption{$E_2$}
        \label{fig:e2_corr}
    \end{subfigure}
    \hfill
    \begin{subfigure}{0.13\linewidth}
        \centering
        \includegraphics[width=\linewidth]{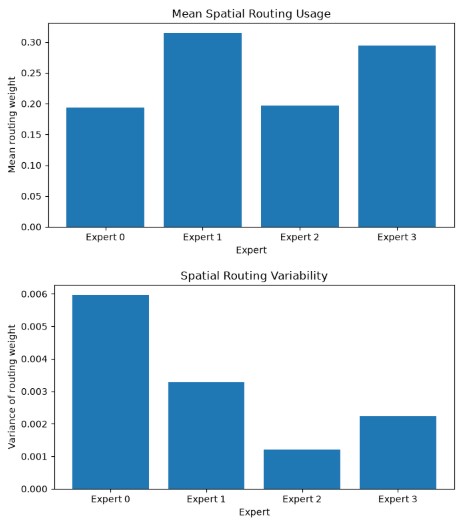}
        \caption{$E_3$}
        \label{fig:e3_corr}
    \end{subfigure}
    \hfill
    \begin{subfigure}{0.13\linewidth}
        \centering
        \includegraphics[width=\linewidth]{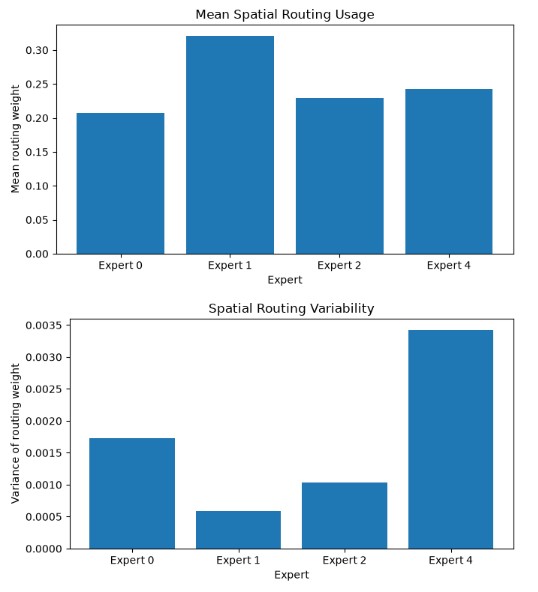}
        \caption{$E_4$}
        \label{fig:e4_corr}
    \end{subfigure}
    \begin{subfigure}{0.13\linewidth}
        \centering
        \includegraphics[width=0.88\linewidth]{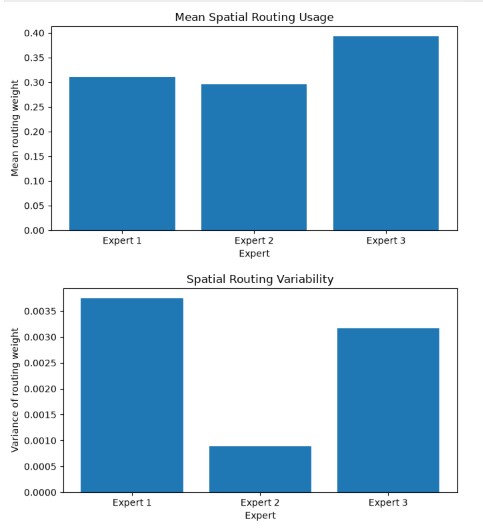}
        \caption{$E0$ and $E_4$}
        \label{fig:e04_corr}
    \end{subfigure}
    \begin{subfigure}{0.13\linewidth}
        \centering
        \includegraphics[width=0.73\linewidth]{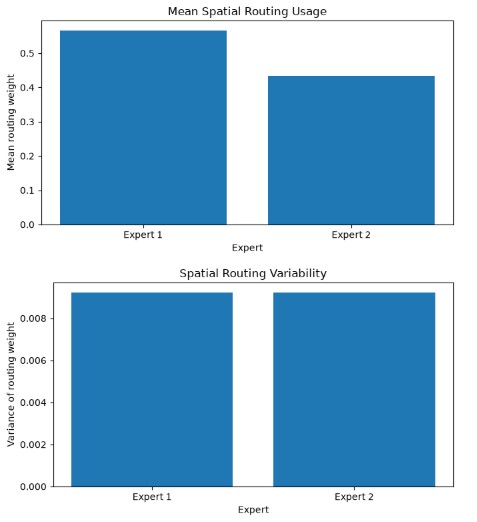}
        \caption{$E0, E3$ and $E_4$}
        \label{fig:e04_corr}
    \end{subfigure}

    \caption{Mean spatial routing usage and spatial routing variability for the abltations along with the 5 expert model. The experts exhibit non-uniform mean usage and different degrees of spatial variation in their routing weights.}
\label{fig:sptial usage}
\end{figure*}

Figure~\ref{fig:sptial usage} shows that both expert usage and spatial
routing variability depend on the composition of the expert bank. In the
full five-expert configuration, routing is non-uniform, with $E_3$
receiving the largest mean routing weight and $E_4$ the smallest.
Removing individual experts redistributes the routing weights among the
remaining operators, and in some configurations produces substantially
more concentrated expert usage. The spatial variance of the routing
weights likewise differs across experts and changes when the available
expert set is modified. Thus, the router does not simply apply a fixed
global weighting to the expert bank; instead, the relative contribution
and spatial variability of the experts are jointly determined by the
learned routing function and the available expert composition.

\begin{figure*}[t]
    \centering

    \begin{subfigure}{0.48\linewidth}
        \centering
        \includegraphics[width=\linewidth]{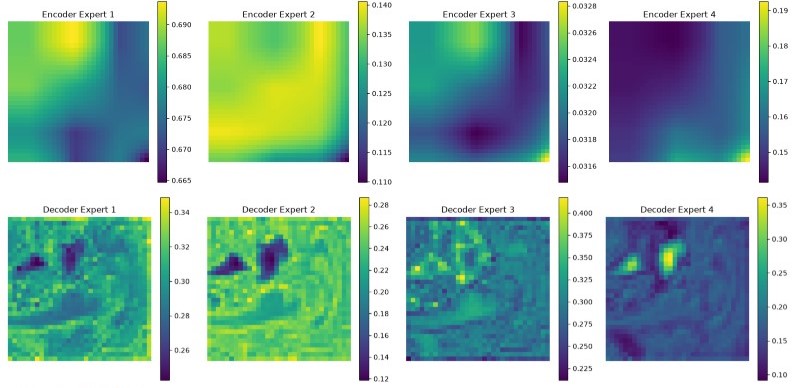}
        \caption{Expert $E_0$}
        \label{fig:e0_enc_dec}
    \end{subfigure}
    \hfill
    \begin{subfigure}{0.48\linewidth}
        \centering
        \includegraphics[width=\linewidth]{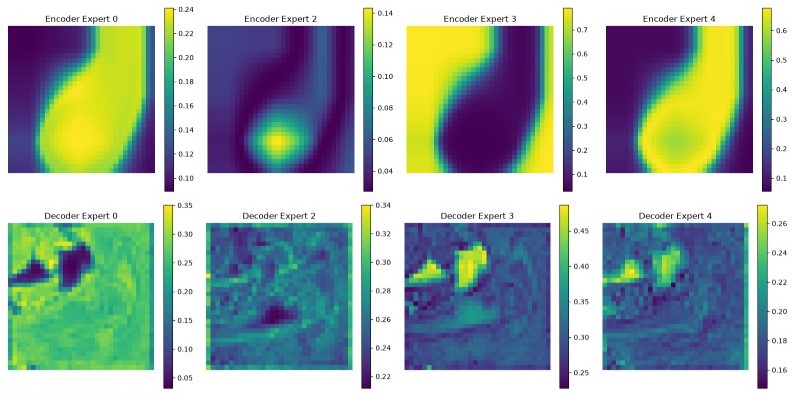}
        \caption{Expert $E_1$}
        \label{fig:e1_enc_dec}
    \end{subfigure}

    \vspace{0.5em}

    \begin{subfigure}{0.48\linewidth}
        \centering
        \includegraphics[width=\linewidth]{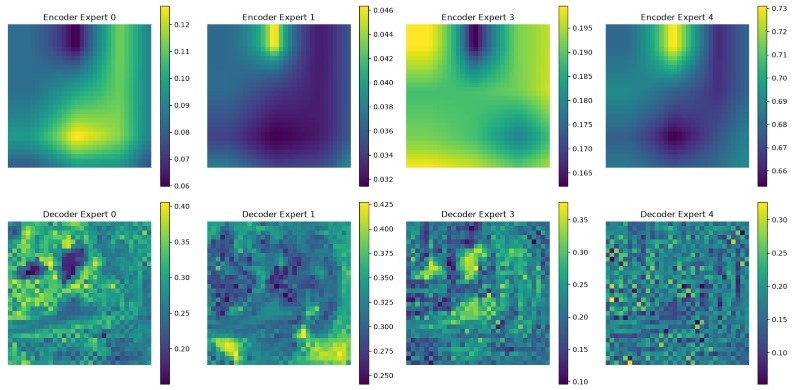}
        \caption{Expert $E_2$}
        \label{fig:e2_enc_dec}
    \end{subfigure}
    \hfill
    \begin{subfigure}{0.48\linewidth}
        \centering
        \includegraphics[width=\linewidth]{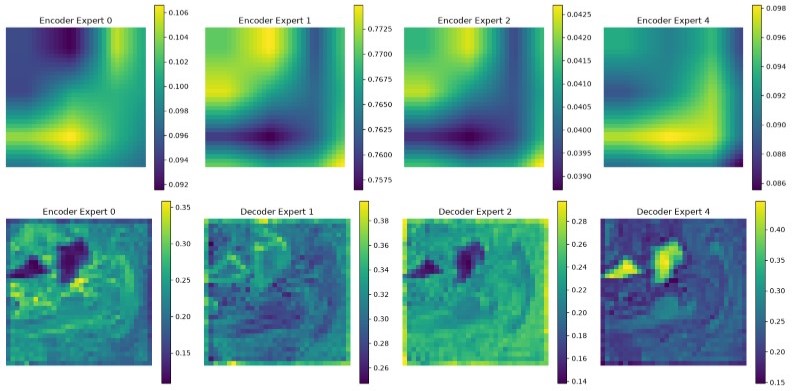}
        \caption{Expert $E_3$}
        \label{fig:e3_enc_dec}
    \end{subfigure}
    
    \vspace{0.5em}

    \begin{subfigure}{0.48\linewidth}
        \centering
        \includegraphics[width=\linewidth]{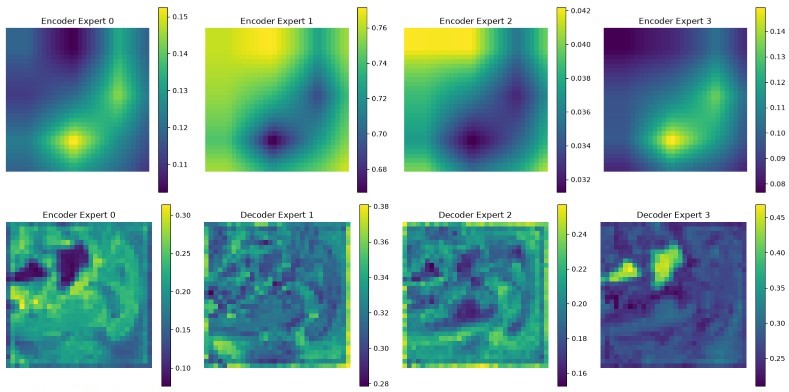}
        \caption{Expert $E_4$}
        \label{fig:e4_enc_dec}
    \end{subfigure}
    \begin{subfigure}{0.48\linewidth}
        \centering
        \includegraphics[width=0.8\linewidth]{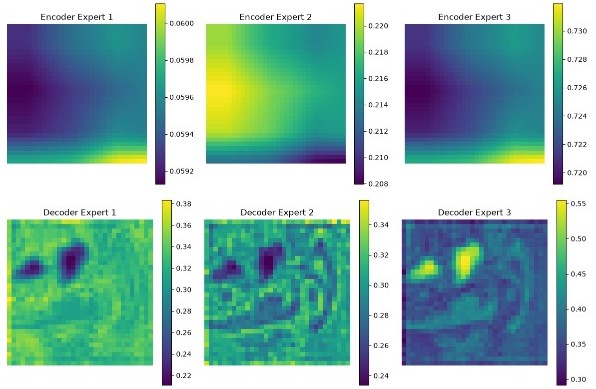}
        \caption{Expert $E0$ and $E_4$}
        \label{fig:e04_enc_dec}
    \end{subfigure}
    \vspace{0.5em}
    \begin{subfigure}{0.48\linewidth}
        \centering
        \includegraphics[width=0.6\linewidth]{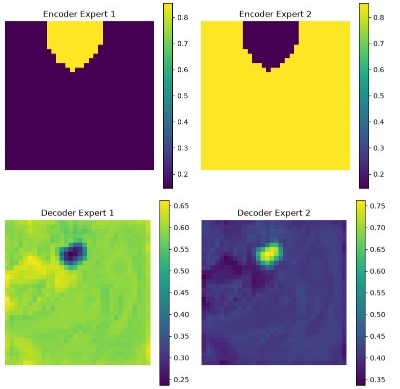}
        \caption{Expert $E0$, $E3$ and $E_4$}
        \label{fig:e034_enc_dec}
    \end{subfigure}

    \caption{Correlation between expert response magnitude and structural
    properties before and after spatial routing. Each subfigure shows the
    corresponding expert. The upper panel reports correlations for the
    unrouted expert responses, while the lower panel reports correlations
    for the routed expert contributions.}
    \label{fig:expert_enc_dec}
\end{figure*}
The unrouted responses exhibit a pronounced correlation pattern for
$E_1$, which shows the strongest positive association across all four
structural measures. After routing, this pattern changes substantially.
For example, $E_0$ changes from negative correlations across all four
structural measures to positive correlations, while $E_4$ becomes more
negatively associated with the structural measures. The correlations of
$E_1$ remain positive but are reduced for several structural properties.

These results indicate that spatial routing changes the relative
association of individual expert contributions with the structural
characteristics of the input. Importantly, these measurements describe
correlation rather than causation: they characterize how the routed
contributions are associated with image structure rather than establishing
that the router explicitly selects experts based on a particular
structural property.

\subsection{Structure-Dependent Expert Correlations}
\label{app:structure_analysis}
To further examine how expert composition affects the learned
specialization patterns, we analyze the relationship between individual
expert responses and observable structural properties of the input under
different expert ablations. For each configuration, we measure the
correlation between the response magnitude of each available expert and
four structural quantities computed from the input volume: overall
gradient magnitude, in-plane gradient magnitude, through-plane gradient
magnitude, and Laplacian magnitude.

For an expert $k$ with feature response $F_k$, we define its response
magnitude at spatial location $p$ as
\begin{equation}
A_k(p)
=
\sqrt{
\frac{1}{C}
\sum_{c=1}^{C} F_{k,c}(p)^2
}.
\end{equation}
We then compute the Pearson correlation between $A_k$ and each structural
map $S$ over the spatial locations of each test volume and average the
resulting correlations across the test set. To distinguish the intrinsic
response of an expert from its contribution after routing, we additionally
compute the correlation of the routed response
\begin{equation}
C_k(p) = w_k(p) A_k(p),
\end{equation}
where $w_k(p)$ denotes the spatial routing weight assigned to expert $k$.

These measurements should be interpreted as associations rather than
causal effects. In particular, a positive correlation indicates that an
expert's response magnitude tends to be larger in regions with larger
values of the corresponding structural quantity; it does not imply that
the expert is responsible for generating that structure.

\begin{figure*}[t]
    \centering

    \begin{subfigure}{0.22\linewidth}
        \centering
        \includegraphics[width=\linewidth]{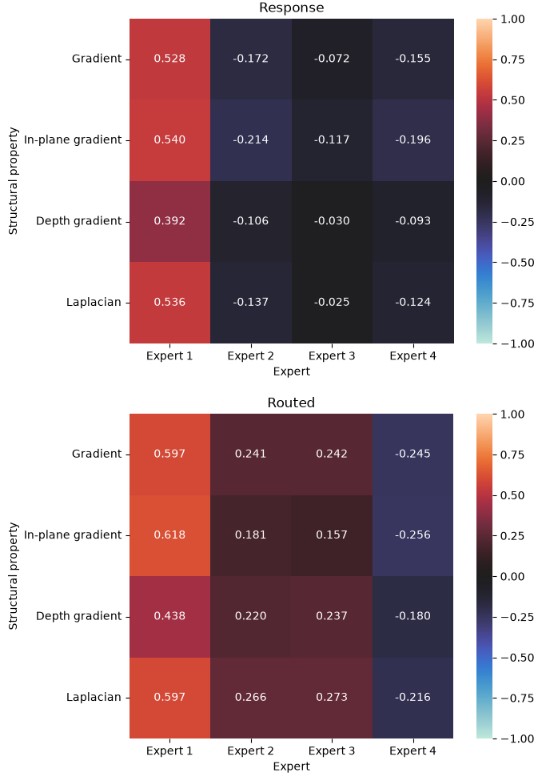}
        \caption{$E_0$}
        \label{fig:e0_freq}
    \end{subfigure}
    \hfill
    \begin{subfigure}{0.22\linewidth}
        \centering
        \includegraphics[width=\linewidth]{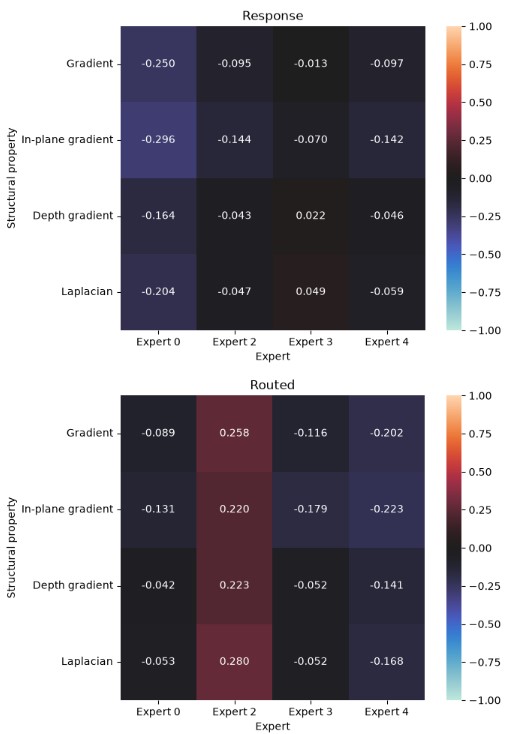}
        \caption{$E_1$}
        \label{fig:e1_corr}
    \end{subfigure}
    \hfill
    \begin{subfigure}{0.22\linewidth}
        \centering
        \includegraphics[width=\linewidth]{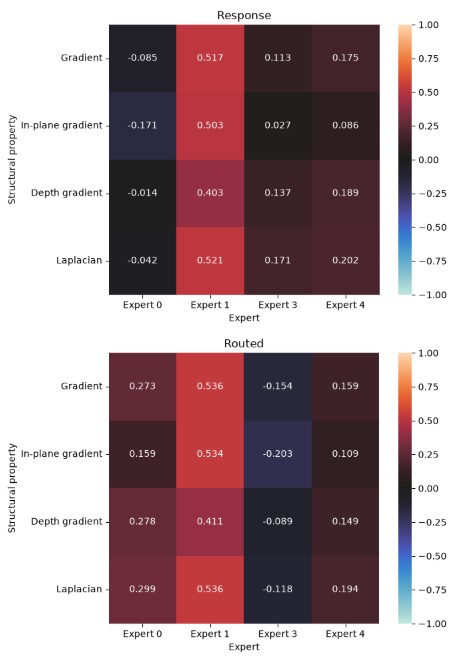}
        \caption{$E_2$}
        \label{fig:e2_corr}
    \end{subfigure}
    \hfill
    \begin{subfigure}{0.22\linewidth}
        \centering
        \includegraphics[width=\linewidth]{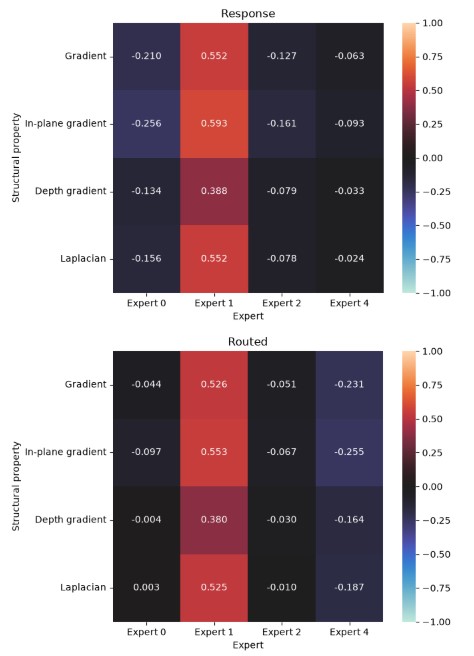}
        \caption{$E_3$}
        \label{fig:e3_corr}
    \end{subfigure}

    \vspace{0.5cm}

    \begin{subfigure}{0.22\linewidth}
        \centering
        \includegraphics[width=\linewidth]{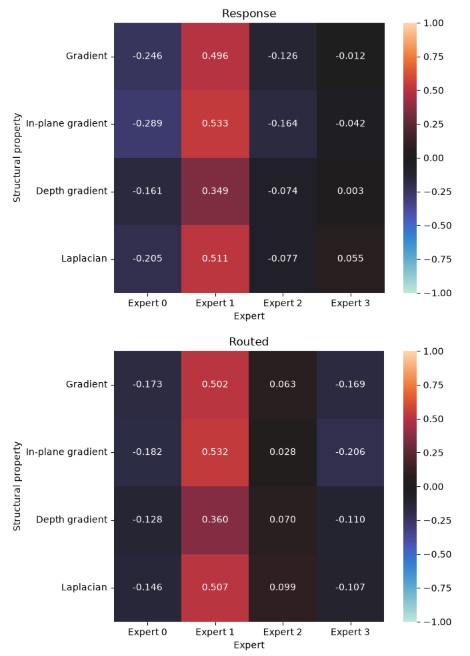}
        \caption{$E_4$}
        \label{fig:e4_corr}
    \end{subfigure}
    \hfill
    \begin{subfigure}{0.22\linewidth}
        \centering
        \includegraphics[width=\linewidth]{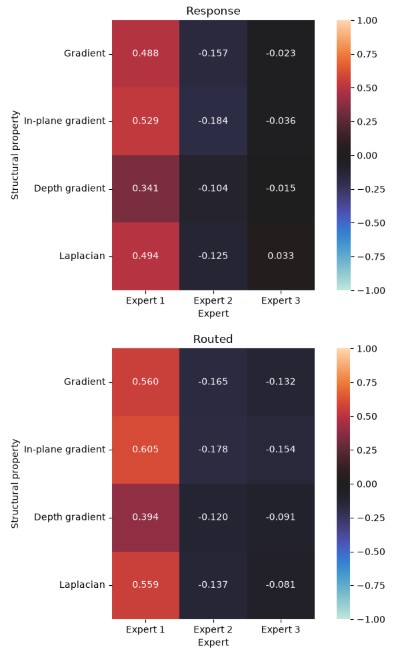}
        \caption{$E_0$ and $E_4$}
        \label{fig:e04_corr}
    \end{subfigure}
    \hfill
    \begin{subfigure}{0.22\linewidth}
        \centering
        \includegraphics[width=\linewidth]{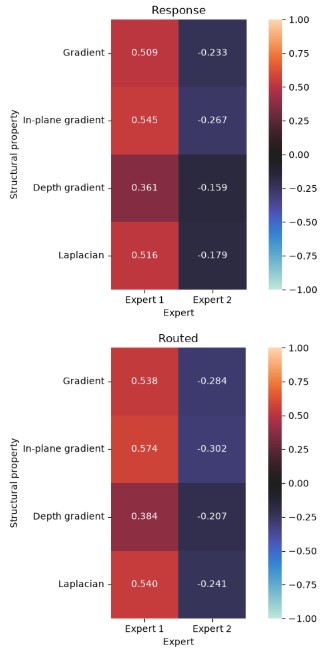}
        \caption{$E_0$, $E_3$ and $E_4$}
        \label{fig:e034_corr}
    \end{subfigure}

    \caption{Structural correlations of the expert responses before and after spatial routing. Each subfigure corresponds to an individual expert or a combination of experts.}
    \label{fig:struct_corr}
\end{figure*}

Figure \ref{fig:struct_corr} results show that the structural association patterns depend on the
available expert composition. In the full expert configuration, the
individual experts exhibit substantially different correlation patterns
with the structural measures, indicating that the learned operators do
not respond uniformly to the same input characteristics. Removing an
expert changes both the magnitude and distribution of these correlations
among the remaining experts. In several reduced configurations, one
remaining expert becomes strongly associated with the gradient- and
Laplacian-based measures, while the other experts exhibit weaker or
opposing associations.

Importantly, these ablations do not establish that a particular expert is
uniquely responsible for a particular structural property. Because the
experts are jointly trained and the routing weights form a compositional
mixture, removing one operator changes the representation available to
the remaining operators and can consequently alter their learned
responses. We therefore interpret these experiments as evidence that
expert composition influences the resulting specialization, rather than
as isolated measurements of individual expert importance.

\subsection{Frequency-Dependent Expert Responses}
\label{app:frequency_analysis}

We additionally characterize the frequency-dependent behavior of the
experts using controlled sinusoidal inputs. We generate sinusoidal inputs
along a fixed in-plane direction while varying the spatial frequency,
keeping the input amplitude and spatial orientation fixed. For each
frequency, we measure the mean response magnitude of each expert before
and after spatial routing.

\begin{figure*}[t]
    \centering

    \begin{subfigure}{0.22\linewidth}
        \centering
        \includegraphics[width=\linewidth]{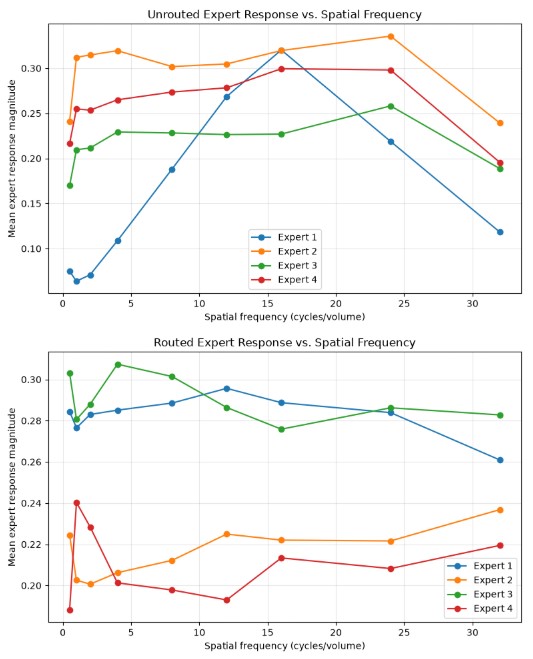}
        \caption{$E_0$}
        \label{fig:e0_freq}
    \end{subfigure}
    \hfill
    \begin{subfigure}{0.22\linewidth}
        \centering
        \includegraphics[width=\linewidth]{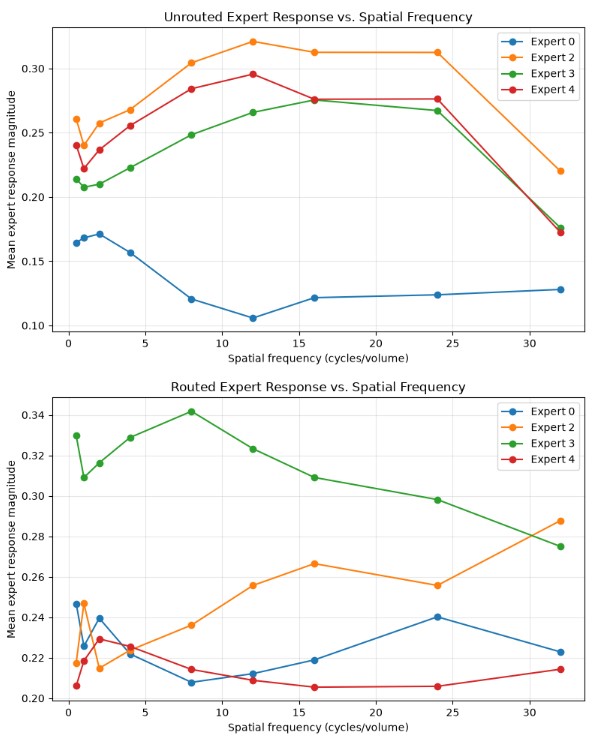}
        \caption{$E_1$}
        \label{fig:e1_freq}
    \end{subfigure}
    \hfill
    \begin{subfigure}{0.22\linewidth}
        \centering
        \includegraphics[width=\linewidth]{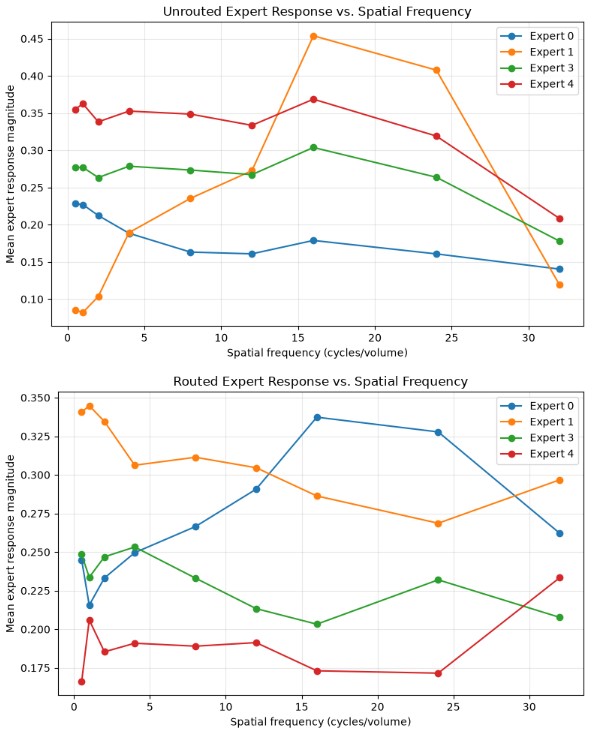}
        \caption{$E_2$}
        \label{fig:e2_freq}
    \end{subfigure}
    \hfill
    \begin{subfigure}{0.22\linewidth}
        \centering
        \includegraphics[width=\linewidth]{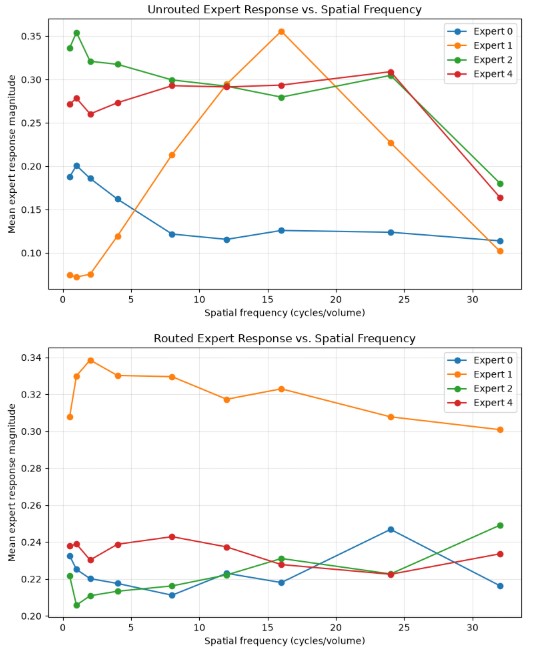}
        \caption{$E_3$}
        \label{fig:e3_freq}
    \end{subfigure}

    \vspace{0.5cm}

    \begin{subfigure}{0.22\linewidth}
        \centering
        \includegraphics[width=\linewidth]{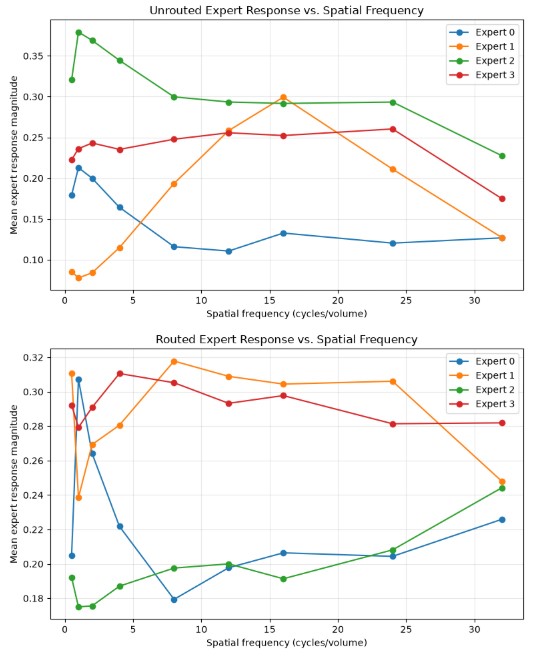}
        \caption{$E_4$}
        \label{fig:e4_freq}
    \end{subfigure}
    \hfill
    \begin{subfigure}{0.22\linewidth}
        \centering
        \includegraphics[width=\linewidth]{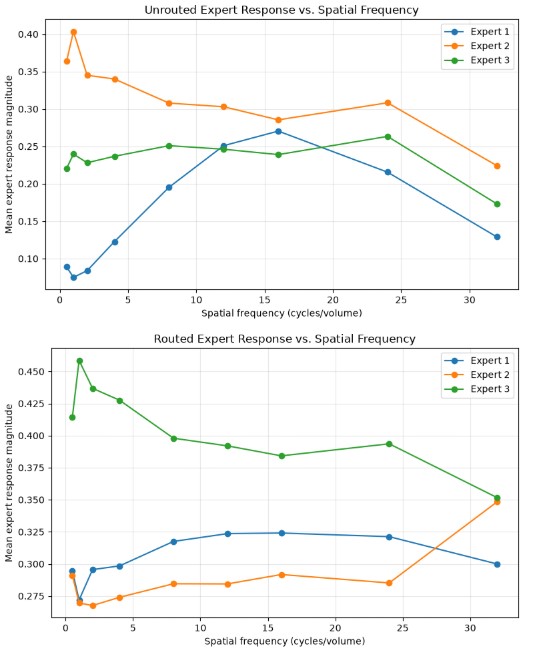}
        \caption{$E_0$, $E_4$}
        \label{fig:e04_freq}
    \end{subfigure}
    \hfill
    \begin{subfigure}{0.22\linewidth}
        \centering
        \includegraphics[width=\linewidth]{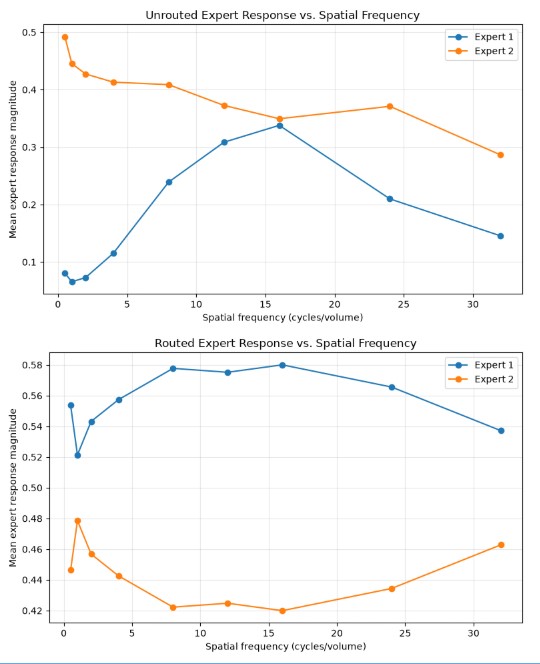}
        \caption{$E_0$, $E_3$, $E_4$}
        \label{fig:e034_freq}
    \end{subfigure}

    \caption{Frequency characteristics of individual experts and expert combinations before and after spatial routing.}
    \label{fig:freq_rout_unrout}
\end{figure*}

\begin{figure*}

    \caption{Correlation between expert response magnitude and structural
    properties before and after spatial routing. Each subfigure shows the
    corresponding expert. The upper panel reports correlations for the
    unrouted expert responses, while the lower panel reports correlations
    for the routed expert contributions.}
    \label{fig:expert_freq}
\end{figure*}

The unrouted experts exhibit distinct frequency-dependent response
profiles. In particular, the experts differ substantially in both their
response magnitude and how that magnitude changes across spatial
frequencies. Following spatial routing, these response profiles are
substantially modified, with the relative contribution of the experts
changing across the frequency range.

The results therefore provide a controlled characterization of the
frequency-dependent behavior of the heterogeneous expert bank and show
that the composition of expert contributions changes when spatial
routing is applied. Because the sinusoidal inputs are controlled
synthetic stimuli rather than samples from the training distribution,
these results are interpreted as a characterization of the operators and
their routing behavior rather than as evidence of a specific
frequency-selection mechanism learned from natural images.

\subsection{Seed Variability}
\label{app:seed}

To assess the sensitivity of the learned expert decomposition to random
initialization, we train the five-expert model using three independent
random seeds. We observe variation in the resulting spatial routing
patterns across runs, indicating that the particular decomposition of
functional roles among the expert indices can vary with initialization.

In particular, the spatial routing distributions and the structural
associations of individual experts vary across seeds. An expert exhibiting
a strong association with a particular structural property in one run need
not exhibit the same association in another. We therefore do not interpret
individual expert indices as having fixed semantic roles. Instead, our
analysis focuses on whether differentiated expert responses and
spatially varying expert contributions persist across independent
training runs.

The mean absolute response correlation varies from
$0.58$ to $0.63$ across the three seeds, indicating that the overall
degree of response redundancy remains comparatively stable despite
variation in the identity of individual expert responses.

These results motivate interpreting expert specialization as a property
of the learned expert composition rather than as a fixed assignment of
semantic functions to individual expert indices. The expert-removal
experiments in Section~\ref{app:structure_analysis} further examine
how this decomposition changes when the available operator set is
modified.

\begin{figure}[H]
\begin{center}
\includegraphics[width=0.65\columnwidth]{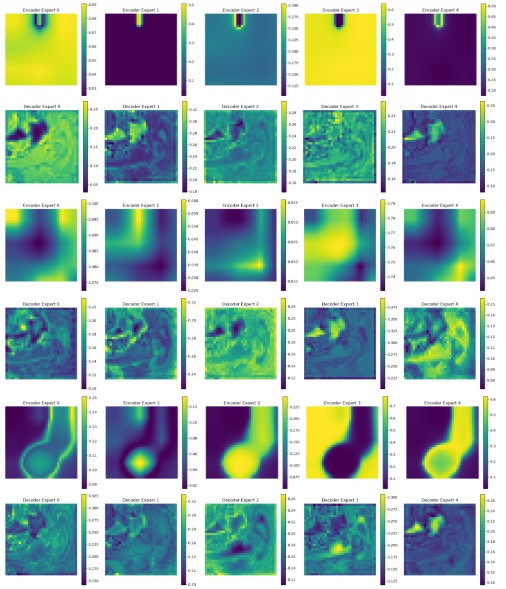}
\end{center}
\caption{Encoder and decoder spatial routing maps across three independent random seeds}
\label{recon}
\end{figure}

\section{Experimental Setup and Reproducibility}
\label{app:experimental}
\subsection{Dataset and Preprocessing}
\label{app:dataset}

We evaluate the proposed formulation on the IXI-T1 dataset using an
80\%/10\%/10\% train-validation-test split at the volume level. All
experiments operate on three-dimensional T1-weighted MRI volumes. NIfTI
volumes are converted to floating-point arrays and, when necessary, the
first volume is selected from four-dimensional NIfTI inputs. The resulting
volumes are reordered from $[H,W,D]$ to $[D,H,W]$ before further
processing.

To reduce the effect of scanner- and volume-dependent intensity ranges,
each volume is independently normalized using percentile-based intensity
scaling. Specifically, the 1st and 99th intensity percentiles are used as
lower and upper bounds, respectively. Intensities outside this range are
clipped, after which the volume is linearly scaled to $[0,1]$.

For training, volumes are cropped to
$128\times128\times128$ voxels. Random three-dimensional crops are sampled
during training, while center crops are used when random cropping is
disabled. We additionally apply simple spatial augmentation by independently
flipping the volumes along the two in-plane spatial axes with probability
$0.5$ for each axis.

The standard autoencoder experiments use the normalized high-resolution
volume directly as both the input and reconstruction target. Thus, for an
input volume $x$, the training objective is to reconstruct the same
$128\times128\times128$ volume.

\subsection{Training Configuration}
\label{app:training}

All autoencoder variants are trained using the same reconstruction
objective and optimization procedure. Models are trained for 20 epochs
using the same training and validation splits. The five-expert
configuration is used as the reference model, while reduced expert sets
are used for the expert-composition ablations.

Models are optimized using AdamW with a learning
rate of $1\times10^{-4}$. No learning-rate scheduler is used. Given an
input volume $x$ and its reconstruction $\hat{x}$, the training objective
is the voxel-wise mean squared error
\begin{equation}
\mathcal{L}_{\mathrm{MSE}}
=
\frac{1}{N}
\sum_{i=1}^{N}
(\hat{x}_i-x_i)^2,
\end{equation}
where $N$ is the number of voxels in the input volume. The same
reconstruction objective is used during validation.

Models are trained from random initialization. For experiments involving
multiple random seeds, a separate model instance is initialized for each
seed. The seed-variability analysis uses three independent random seeds,
as described in Appendix~\ref{app:seed}.

\subsection{Evaluation Protocol}
\label{app:evaluation}

All reconstruction metrics are computed on the held-out test volumes without
masking. For each test volume, the model produces a reconstructed volume
$\hat{x}$ from the input volume $x$. We compute MSE, PSNR, and three-dimensional
SSIM independently for each volume and subsequently aggregate the resulting
values across the test set.

The mean squared error for a test volume is computed as
\begin{equation}
\mathrm{MSE}
=
\frac{1}{N}
\sum_{i=1}^{N}
(\hat{x}_i-x_i)^2,
\end{equation}
where $N$ is the number of voxels in the volume. PSNR is computed from the
per-volume MSE using a data range of $1$:
\begin{equation}
\mathrm{PSNR}
=
10\log_{10}
\left(
\frac{1}{\mathrm{MSE}}
\right).
\end{equation}
For each volume, we additionally compute three-dimensional structural
similarity (SSIM) using the same data range. The final reported values are
the mean and standard deviation across test volumes. Median values are also
retained for additional analysis.

All three metrics are computed independently for each volume before
aggregation, such that each test volume contributes equally to the reported
statistics. No test-time masking or voxel selection is applied.

In addition to reconstruction quality, we evaluate the behavior of the
individual convolutional experts and the spatial routing mechanism. For an
expert $k$, its response magnitude at spatial location $p$ is defined as
\begin{equation}
A_k(p)
=
\sqrt{
\frac{1}{C}
\sum_{c=1}^{C}
F_{k,c}(p)^2
},
\end{equation}
where $F_k$ denotes the feature response produced by expert $k$ and $C$ is
the number of output channels. The corresponding routed contribution
magnitude is
\begin{equation}
C_k(p)=w_k(p)A_k(p),
\end{equation}
where $w_k(p)$ is the spatial routing weight assigned to expert $k$.

For expert-response redundancy, we compute the Pearson correlation between
pairs of expert response maps and report the mean absolute pairwise
correlation,
\begin{equation}
R =
\frac{2}{K(K-1)}
\sum_{i<j}
\left|\rho_{ij}\right|,
\end{equation}
where $K$ is the number of available experts and $\rho_{ij}$ denotes the
Pearson correlation between the response maps of experts $i$ and $j$.
Higher values indicate greater similarity between expert responses.

We additionally measure the entropy of the routing distribution to
characterize the concentration of the expert mixture. Given the routing
weights $\mathbf{w}(p)$, the normalized entropy is
\begin{equation}
H(p)
=
-\frac{1}{\log K}
\sum_{k=1}^{K}
w_k(p)\log w_k(p).
\end{equation}
The entropy is averaged over spatial locations and test volumes. Higher
values correspond to a more distributed routing mixture, whereas lower
values indicate a more concentrated distribution.

For structural analyses, we compute gradient magnitude, in-plane gradient
magnitude, through-plane gradient magnitude, and Laplacian magnitude
directly from the input volume. Pearson correlations between these
structural maps and both $A_k(p)$ and $C_k(p)$ are computed over spatial
locations and averaged across the test set. These measurements are
interpreted as spatial associations rather than causal relationships.

Finally, we characterize the frequency response of the individual experts
using controlled three-dimensional sinusoidal inputs with varying spatial
frequency. For a frequency $f$, the input is defined as
\begin{equation}
x_f(x,y,z)
=
A\sin\left(
\frac{2\pi f x}{W}+\phi
\right),
\end{equation}
where $W$ is the volume width and $A$ and $\phi$ denote the amplitude and
phase. We measure both the response magnitude of each expert and the
corresponding mean routing weights across the volume. This experiment
provides a controlled characterization of frequency-dependent expert
behavior rather than an evaluation on natural MRI inputs.

\end{document}